\documentclass{article}
\PassOptionsToPackage{numbers,sort}{natbib}
\PassOptionsToPackage{table}{xcolor}
\usepackage[preprint]{neurips_2026}
\usepackage[T1]{fontenc}
\usepackage[utf8]{inputenc}
\usepackage[scaled=0.96]{inconsolata}
\usepackage{amsmath,amssymb,mathtools,dsfont,amsthm}
\usepackage{microtype,graphicx,booktabs,array,tabularx,multirow,makecell}
\usepackage{placeins,needspace,enumitem}
\usepackage{xcolor,tikz}
\usetikzlibrary{arrows.meta,calc}
\usepackage{caption}
\usepackage{xurl}
\usepackage[hidelinks,unicode]{hyperref}
\usepackage{bookmark}
\hypersetup{
  pdftitle={CaRP: Confidence and Reliability in Parsing},
  pdfsubject={A Benchmark for Word and Block Confidence in Document Parsing},
  pdfauthor={Morgan Fung, Mohammed Wazir Adain, Ritvik Pandey},
  pdfkeywords={document parsing, optical character recognition, confidence calibration, error detection, selective prediction}
}

\makeatletter
\renewcommand{\@notice}{}
\makeatother
\definecolor{PulseBrand}{HTML}{0E7BC9}
\definecolor{PulseBlue}{HTML}{0B6AAE}
\definecolor{PulseNavy}{HTML}{084873}
\definecolor{PulseTint}{HTML}{E6F2FB}
\definecolor{PulseLine}{HTML}{B7D8F0}

\newcommand{\ind}{\mathds{1}}
\newcounter{definition}
\newcommand{\CarpDefinition}[1]{%
  \par\Needspace{4\baselineskip}\refstepcounter{definition}%
  \label{def:\thedefinition}\textbf{Definition \thedefinition\ (#1).}%
}
\newcommand{\CarpAppendix}[1]{%
  \FloatBarrier
  \section{#1}\label{app:\thesection}%
  \setcounter{table}{0}\setcounter{figure}{0}%
  \renewcommand{\thetable}{\thesection\arabic{table}}%
  \renewcommand{\thefigure}{\thesection\arabic{figure}}%
  \renewcommand{\theHtable}{appendix.\thesection.\arabic{table}}%
  \renewcommand{\theHfigure}{appendix.\thesection.\arabic{figure}}%
}

\newcolumntype{Q}[1]{>{\raggedright\arraybackslash}m{\dimexpr#1\linewidth-2\tabcolsep\relax}}
\newcolumntype{U}[1]{>{\centering\arraybackslash}m{\dimexpr#1\linewidth-2\tabcolsep\relax}}

\newcommand{\CarpTableStyle}{%
  \centering\fontsize{9pt}{9.85pt}\selectfont
  \setlength{\parskip}{0pt}%
  \setlength{\tabcolsep}{1.5pt}%
  \setlength{\extrarowheight}{.6pt}%
  \renewcommand{\arraystretch}{1}%
  \setlength{\aboverulesep}{0pt}%
  \setlength{\belowrulesep}{0pt}%
}
\newcommand{\CarpHead}[1]{{\sffamily\bfseries\footnotesize\color{PulseNavy}#1}}
\newcommand{\CarpUp}{\nobreak\hspace{.15em}\ensuremath{\uparrow}}
\newcommand{\CarpDown}{\nobreak\hspace{.15em}\ensuremath{\downarrow}}
\newcommand{\CarpNA}{{\color{PulseNavy!75!white}\textemdash}}

\newcommand{\CarpNote}[1]{%
  \par\vspace{4pt}\begingroup
  \fontsize{8pt}{10pt}\selectfont\raggedright\textit{Note.}\enspace #1\par
  \endgroup
}
\newcommand{\CarpTop}{\arrayrulecolor{PulseBlue}\toprule[.85pt]\rowcolor{PulseTint}}
\newcommand{\CarpMid}{\arrayrulecolor{PulseLine}\midrule[.4pt]}
\newcommand{\CarpBottom}{\arrayrulecolor{PulseBlue}\bottomrule[.65pt]}
\newcommand{\CarpBand}{\CarpMid\rowcolor{PulseTint}}
\newcommand{\CarpInterval}[2]{\makebox[\linewidth][c]{\footnotesize[#1,\,#2]}}
\newcommand{\CarpValue}[3]{\makebox[\linewidth][c]{#1}\newline{\color{black!76}\CarpInterval{#2}{#3}}}
\newcommand{\CarpDataRows}{\renewcommand{\arraystretch}{1.18}}
\newcommand{\CarpTextRows}{\setlength{\tabcolsep}{3pt}\renewcommand{\arraystretch}{1.32}}
\newcommand{\CarpValueN}[4]{\CarpValue{#1\hspace{2pt}{\footnotesize\color{PulseNavy}$n{=}#4$}}{#2}{#3}}
\newcommand{\CarpRuleGroup}[2]{\rowcolor{PulseTint!48!white}\multicolumn{8}{l}{\CarpHead{#1}\quad Shared $n=#2$}\\}

\newcommand{\CarpTableOne}{%
\begin{table}[!htbp]
\CarpTableStyle\CarpDataRows
\caption{Composition of the full dataset. The last two columns count PDFs with at least one annotated table and PDFs tagged for handwriting.}\label{tab:1}
\begin{tabular}{Q{.20}U{.12}U{.12}U{.14}U{.22}U{.20}}
\CarpTop
\CarpHead{Cohort} & \CarpHead{PDFs} & \CarpHead{Pages} & \CarpHead{Regions} & \CarpHead{With tables} & \CarpHead{Handwriting} \\
\CarpMid
Challenge & 250 & 553 & 10,876 & 122 & 25 \\
Control & 50 & 91 & 1,774 & 22 & 5 \\
\CarpMid
\textbf{Total} & \textbf{300} & \textbf{644} & \textbf{12,650} & \textbf{144} & \textbf{30} \\
\CarpBottom
\end{tabular}
\end{table}%
}

\newcommand{\CarpTableTwo}{%
\begin{table}[!htbp]
  \CarpTableStyle\CarpDataRows
  \caption{Confidence scores by model and serving provider}\label{tab:2}
  \begin{tabular}{Q{.27}Q{.22}Q{.20}Q{.31}}
    \CarpTop
    \CarpHead{Model} & \CarpHead{Serving provider} & \CarpHead{Level} & \CarpHead{Confidence source} \\
    \CarpMid
    Pulse Ultra OCR & Pulse AI & Word & OCR word confidence \\
    Pulse Ultra 3 & Pulse AI & Block & Calibrated block similarity \\
    \CarpMid
    GPT-6.2 Sol & OpenAI & Word and block & Prompted estimates \\
    Claude Opus 5.5 & Anthropic & Word and block & Prompted estimates \\
    Kimi K3.1 Pro & DeepInfra & Word and block & Prompted estimates \\
    DeepSeek V4.1 Flash & DeepInfra & Word and block & Prompted estimates \\
    Nemotron 3.5 Super VL & Crusoe & Word and block & Prompted estimates \\
    \CarpBottom
  \end{tabular}
  \CarpNote{We asked each prompted model for the probability of exact word transcription and the expected normalized character similarity of each block. We accessed DeepInfra and Crusoe through OpenRouter (Appendix~\ref{app:E.4}).}
\end{table}%
}

\newcommand{\CarpTableThree}{%
\begin{table}[!htbp]
  \CarpTableStyle\CarpDataRows
  \caption{Parsing quality, pooled word-confidence metrics, and indicative cost}\label{tab:3}
  \begin{tabular}{Q{.250}U{.17}U{.18}U{.115}U{.135}U{.15}}
    \CarpTop
    \CarpHead{System} & \CarpHead{Parsing score\newline (0--100)\CarpUp} & \CarpHead{Word\newline agreement (\%)\CarpUp} & \CarpHead{ECE\newline (pp)\CarpDown} & \CarpHead{AUROC\CarpUp} & \CarpHead{USD/page\CarpDown} \\
    \CarpMid
    Pulse Ultra 3 & 85.45 & \CarpNA{} & \CarpNA{} & \CarpNA{} & \CarpNA{} \\
    Pulse Ultra OCR & \CarpNA{} & 97.42 & 1.82 & 0.909 & \CarpNA{} \\
    GPT-6.2 Sol & 84.16 & 98.88 & 0.60 & 0.769 & 0.1109 \\
    Claude Opus 5.5 & 83.50 & 98.74 & 3.36 & 0.902 & 0.3170 \\
    Kimi K3.1 Pro & 76.54 & 97.84 & 0.72 & 0.714 & 0.1856 \\
    DeepSeek V4.1 Flash & 56.85 & 93.57 & 4.69 & 0.660 & 0.0122 \\
    Nemotron 3.5 Super VL & 56.98 & 92.14 & 4.17 & 0.694 & 0.0136 \\
    \CarpBottom
  \end{tabular}
  \CarpNote{Parsing scores average over 298 documents. Word metrics pool scored words. ECE is in percentage points (pp). Costs cover 644 attempted pages and include retries and failures with recorded usage. A dash marks an unreported value. See Appendix~\ref{app:E.1}.}
\end{table}%
}

\newcommand{\CarpTableFour}{%
\begin{table}[!htbp]
  \CarpTableStyle\CarpDataRows
  \caption{Word coverage, retention and errors at a confidence cutoff of 0.95}\label{tab:4}
  \begin{tabular}{Q{.18}U{.149}U{.205}U{.14}U{.17}U{.156}}
    \CarpTop
    \CarpHead{System} & \CarpHead{Scored\newline words} & \CarpHead{Scored\newline cov. (\%)\CarpUp} & \CarpHead{Retained\newline (\%)\CarpUp} & \CarpHead{Retained\newline error (\%)\CarpDown} & \CarpHead{Errors\newline missed (\%)\CarpDown} \\
    \CarpMid
    Pulse Ultra OCR & 234,350 & 96.16 & 75.55 & 0.47 & 13.75 \\
    GPT-6.2 Sol & 236,293 & 95.90 & 99.57 & 0.97 & 86.22 \\
    Claude Opus 5.5 & 231,640 & 97.22 & 83.24 & 0.25 & 16.50 \\
    Kimi K3.1 Pro & 225,982 & 96.59 & 96.69 & 1.61 & 71.80 \\
    DeepSeek V4.1 & 229,642 & 96.97 & 97.15 & 5.32 & 80.38 \\
    Nemotron 3.5 & 235,130 & 98.68 & 86.91 & 5.39 & 59.61 \\
    \CarpBottom
  \end{tabular}
  \CarpNote{Coverage uses all emitted words and retention uses scored words. The retained error rate is the percentage of retained words that are incorrect. The last column gives the percentage of all incorrect scored words with $C\ge 0.95$.}
\end{table}%
}

\newcommand{\CarpTableFive}{%
\begin{table}[!htbp]
  \CarpTableStyle\CarpDataRows
  \caption{Block confidence, retention and errors at a confidence cutoff of 0.95}\label{tab:5}
  \begin{tabular}{Q{.18}U{.081}U{.102}U{.104}U{.075}U{.103}U{.110}U{.115}U{.130}}
    \CarpTop
    \CarpHead{System} & \CarpHead{Scored\newline blocks} & \CarpHead{Scored\newline cov. (\%)\CarpUp} & \CarpHead{Mean\newline sim. (\%)\CarpUp} & \CarpHead{ECE\newline (pp)\CarpDown} & \CarpHead{AUROC\CarpUp} & \CarpHead{Retained\newline (\%)\CarpUp} & \CarpHead{Retained\newline error (\%)\CarpDown} & \CarpHead{Errors\newline missed (\%)\CarpDown} \\
    \CarpMid
    Pulse Ultra 3 & 10,566 & 88.12 & 99.24 & 0.11 & 0.843 & 97.82 & 2.04 & 68.95 \\
    GPT-6.2 Sol & 8,865 & 87.04 & 99.55 & 0.29 & 0.803 & 99.86 & 1.97 & 95.08 \\
    Claude Opus 5.5 & 10,438 & 88.49 & 99.43 & 4.25 & 0.791 & 79.11 & 0.70 & 31.35 \\
    Kimi K3.1 Pro & 8,630 & 83.43 & 99.06 & 0.39 & 0.671 & 97.39 & 2.22 & 74.80 \\
    DeepSeek V4.1 & 3,273 & 33.04 & 95.01 & 3.15 & 0.712 & 96.82 & 8.87 & 83.63 \\
    Nemotron 3.5 & 781 & 8.78 & 45.16 & 51.75 & 0.483 & 92.19 & 75.97 & 91.17 \\
    \CarpBottom
  \end{tabular}
  \CarpNote{Coverage uses all emitted blocks. ECE uses continuous similarity. For AUROC and both error measures, a block fails below $\tau=0.95$. The last column gives the share of failed blocks with $C\ge 0.95$.}
\end{table}%
}

\newcommand{\CarpTableAOne}{%
\begin{table}[!htbp]
  \CarpTableStyle
  \caption{95\% confidence intervals for pooled word and block metrics}\label{tab:A1}
  \renewcommand{\CarpInterval}[2]{\makebox[\linewidth][c]{\fontsize{7pt}{8pt}\selectfont[##1,\,##2]}}
  \begin{tabular}{Q{.18}U{.118}U{.118}U{.099}U{.119}U{.119}U{.117}U{.13}}
    \CarpTop
    \CarpHead{Words} & \CarpHead{Scored\newline cov. (\%)\CarpUp} & \CarpHead{Agreement\newline (\%)\CarpUp} & \CarpHead{ECE\newline (pp)\CarpDown} & \CarpHead{AUROC\CarpUp} & \CarpHead{Retained\newline (\%)\CarpUp} & \CarpHead{Retained\newline error (\%)\CarpDown} & \CarpHead{Errors\newline missed (\%)\CarpDown} \\
    \CarpMid
    Pulse Ultra OCR & \CarpInterval{95.30}{96.94} & \CarpInterval{96.90}{97.89} & \CarpInterval{1.55}{2.15} & \CarpInterval{0.892}{0.923} & \CarpInterval{72.13}{78.48} & \CarpInterval{0.37}{0.60} & \CarpInterval{10.64}{17.75} \\
    GPT-6.2 Sol & \CarpInterval{94.85}{96.89} & \CarpInterval{98.53}{99.17} & \CarpInterval{0.33}{0.94} & \CarpInterval{0.717}{0.808} & \CarpInterval{99.32}{99.75} & \CarpInterval{0.71}{1.28} & \CarpInterval{81.24}{90.74} \\
    Claude Opus 5.5 & \CarpInterval{96.54}{97.80} & \CarpInterval{98.44}{99.03} & \CarpInterval{3.09}{3.67} & \CarpInterval{0.874}{0.922} & \CarpInterval{79.33}{86.68} & \CarpInterval{0.18}{0.33} & \CarpInterval{11.36}{22.32} \\
    Kimi K3.1 Pro & \CarpInterval{95.81}{97.33} & \CarpInterval{97.34}{98.24} & \CarpInterval{0.41}{1.08} & \CarpInterval{0.670}{0.760} & \CarpInterval{94.71}{98.09} & \CarpInterval{1.32}{1.94} & \CarpInterval{60.59}{82.77} \\
    DeepSeek V4.1 & \CarpInterval{96.26}{97.66} & \CarpInterval{92.64}{94.35} & \CarpInterval{4.07}{5.49} & \CarpInterval{0.625}{0.695} & \CarpInterval{95.69}{98.27} & \CarpInterval{4.69}{5.94} & \CarpInterval{72.25}{87.65} \\
    Nemotron 3.5 & \CarpInterval{98.34}{98.97} & \CarpInterval{90.84}{93.27} & \CarpInterval{3.09}{5.24} & \CarpInterval{0.652}{0.736} & \CarpInterval{83.68}{89.99} & \CarpInterval{4.47}{6.38} & \CarpInterval{50.30}{68.29} \\
    \CarpBand
    \CarpHead{Blocks} & \CarpHead{Scored\newline cov. (\%)\CarpUp} & \CarpHead{Mean\newline sim. (\%)\CarpUp} & \CarpHead{ECE\newline (pp)\CarpDown} & \CarpHead{AUROC\CarpUp} & \CarpHead{Retained\newline (\%)\CarpUp} & \CarpHead{Retained\newline error (\%)\CarpDown} & \CarpHead{Errors\newline missed (\%)\CarpDown} \\
    \CarpMid
    Pulse Ultra 3 & \CarpInterval{86.05}{90.07} & \CarpInterval{98.94}{99.48} & \CarpInterval{0.06}{0.36} & \CarpInterval{0.782}{0.906} & \CarpInterval{97.16}{98.40} & \CarpInterval{1.36}{2.81} & \CarpInterval{56.68}{79.78} \\
    GPT-6.2 Sol & \CarpInterval{84.75}{89.06} & \CarpInterval{99.44}{99.65} & \CarpInterval{0.19}{0.39} & \CarpInterval{0.726}{0.863} & \CarpInterval{99.77}{99.94} & \CarpInterval{1.46}{2.58} & \CarpInterval{90.67}{98.47} \\
    Claude Opus 5.5 & \CarpInterval{86.62}{90.26} & \CarpInterval{99.06}{99.69} & \CarpInterval{3.81}{4.65} & \CarpInterval{0.725}{0.858} & \CarpInterval{75.28}{82.51} & \CarpInterval{0.38}{1.15} & \CarpInterval{21.43}{41.07} \\
    Kimi K3.1 Pro & \CarpInterval{81.03}{85.61} & \CarpInterval{98.60}{99.45} & \CarpInterval{0.11}{0.78} & \CarpInterval{0.583}{0.773} & \CarpInterval{96.29}{98.24} & \CarpInterval{1.46}{3.19} & \CarpInterval{62.64}{86.04} \\
    DeepSeek V4.1 & \CarpInterval{30.28}{35.73} & \CarpInterval{93.88}{96.04} & \CarpInterval{2.23}{4.19} & \CarpInterval{0.661}{0.752} & \CarpInterval{95.45}{98.06} & \CarpInterval{7.35}{10.52} & \CarpInterval{75.41}{91.74} \\
    Nemotron 3.5 & \CarpInterval{7.25}{10.61} & \CarpInterval{36.52}{53.75} & \CarpInterval{43.45}{60.26} & \CarpInterval{0.391}{0.555} & \CarpInterval{87.99}{95.42} & \CarpInterval{63.03}{88.76} & \CarpInterval{86.97}{94.86} \\
    \CarpBottom
  \end{tabular}
  \CarpNote{Retention requires $C\ge 0.95$. For AUROC and both error measures, a block fails if its similarity is below $\tau=0.95$.}
\end{table}%
}

\newcommand{\CarpTableATwo}{%
\begin{table}[!htbp]
  \CarpTableStyle
  \caption{Pooled word and block results by cohort}\label{tab:A2}
  \newcommand{\CohortMetrics}[2]{\CarpHead{##1\newline (\%)\CarpUp} & \CarpHead{ECE\newline (pp)\CarpDown} & \CarpHead{AUROC\CarpUp} & \CarpHead{Scored\newline ##2}}%
  \begin{tabular}{Q{.18}*{2}{U{.121}U{.074}U{.104}U{.111}}}
    \CarpTop
    & \multicolumn{4}{c}{\CarpHead{Challenge (248 documents)}} & \multicolumn{4}{c}{\CarpHead{Control (50 documents)}} \\
    \CarpBand
    \CarpHead{Words} & \CohortMetrics{Agreement}{words} & \CohortMetrics{Agreement}{words} \\
    \CarpMid
    Pulse Ultra OCR & 97.48 & 1.85 & 0.905 & 198,873 & 97.10 & 1.84 & 0.928 & 35,477 \\
    GPT-6.2 Sol & 98.94 & 0.55 & 0.785 & 200,449 & 98.53 & 0.91 & 0.705 & 35,844 \\
    Claude Opus 5.5 & 98.75 & 3.35 & 0.901 & 197,018 & 98.70 & 3.53 & 0.903 & 34,622 \\
    Kimi K3.1 Pro & 98.01 & 0.56 & 0.704 & 191,589 & 96.86 & 1.65 & 0.751 & 34,393 \\
    DeepSeek V4.1 & 93.70 & 4.60 & 0.649 & 196,356 & 92.80 & 5.38 & 0.718 & 33,286 \\
    Nemotron 3.5 & 92.39 & 3.94 & 0.689 & 199,414 & 90.74 & 5.45 & 0.719 & 35,716 \\
    \CarpBand
    \CarpHead{Blocks} & \CohortMetrics{Mean sim.}{blocks} & \CohortMetrics{Mean sim.}{blocks} \\
    \CarpMid
    Pulse Ultra 3 & 99.22 & 0.11 & 0.835 & 8,998 & 99.37 & 0.12 & 0.922 & 1,568 \\
    GPT-6.2 Sol & 99.56 & 0.28 & 0.815 & 7,560 & 99.48 & 0.33 & 0.742 & 1,305 \\
    Claude Opus 5.5 & 99.42 & 4.23 & 0.791 & 8,977 & 99.53 & 4.34 & 0.786 & 1,461 \\
    Kimi K3.1 Pro & 99.17 & 0.49 & 0.658 & 7,324 & 98.47 & 0.25 & 0.722 & 1,306 \\
    DeepSeek V4.1 & 94.98 & 3.15 & 0.717 & 2,782 & 95.16 & 3.19 & 0.686 & 491 \\
    Nemotron 3.5 & 44.68 & 52.20 & 0.499 & 690 & 48.82 & 48.32 & 0.289 & 91 \\
    \CarpBottom
  \end{tabular}
\end{table}%
}

\newcommand{\CarpTableAThree}{%
\begin{table}[!htbp]
  \CarpTableStyle
  \caption{Pooled confidence scores and supplementary metrics for words and blocks}\label{tab:A3}
  \begin{tabular}{Q{.18}U{.130}U{.169}U{.137}U{.257}U{.127}}
    \CarpTop
    \CarpHead{Words} & \CarpHead{Mean $C$} & \CarpHead{Range of $C$} & \CarpHead{Error AP\CarpUp} & \CarpHead{Error prevalence (\%)} & \CarpHead{MSE\CarpDown} \\
    \CarpMid
    Pulse Ultra OCR & 0.957 & 0.029--0.999 & 0.381 & 2.58 & 0.0199 \\
    GPT-6.2 Sol & 0.995 & 0.001--1.000 & 0.137 & 1.12 & 0.0107 \\
    Claude Opus 5.5 & 0.954 & 0.000--0.990 & 0.161 & 1.26 & 0.0125 \\
    Kimi K3.1 Pro & 0.985 & 0.000--1.000 & 0.119 & 2.16 & 0.0201 \\
    DeepSeek V4.1 & 0.983 & 0.280--1.000 & 0.210 & 6.43 & 0.0588 \\
    Nemotron 3.5 & 0.963 & 0.300--1.000 & 0.200 & 7.86 & 0.0701 \\
    \CarpBand
    \CarpHead{Blocks} & \CarpHead{Mean $C$} & \CarpHead{Range of $C$} & \CarpHead{Error AP\CarpUp} & \CarpHead{Error prevalence (\%)} & \CarpHead{MSE\CarpDown} \\
    \CarpMid
    Pulse Ultra 3 & 0.991 & 0.462--0.999 & 0.343 & 2.90 & 0.0025 \\
    GPT-6.2 Sol & 0.998 & 0.550--1.000 & 0.231 & 2.06 & 0.0009 \\
    Claude Opus 5.5 & 0.952 & 0.300--0.990 & 0.141 & 1.77 & 0.0050 \\
    Kimi K3.1 Pro & 0.987 & 0.250--1.000 & 0.167 & 2.90 & 0.0039 \\
    DeepSeek V4.1 & 0.981 & 0.300--0.995 & 0.305 & 10.27 & 0.0298 \\
    Nemotron 3.5 & 0.969 & 0.650--0.990 & 0.790 & 76.82 & 0.3917 \\
    \CarpBottom
  \end{tabular}
  \CarpNote{Block AP and prevalence use $\tau=0.95$. MSE uses continuous similarity.}
\end{table}%
}

\newcommand{\CarpTableAFour}{%
\begin{table}[!htbp]
  \CarpTableStyle
  \caption{Word agreement and calibration by document}\label{tab:A4}
  \begin{tabular}{Q{.18}U{.077}U{.203}U{.179}U{.157}U{.204}}
    \CarpTop
    \CarpHead{System} & \CarpHead{$n$} & \CarpHead{Agreement (\%)\CarpUp} & \CarpHead{Mean $C$} & \CarpHead{ECE (pp)\CarpDown} & \CarpHead{MSE\CarpDown} \\
    \CarpMid
    Pulse Ultra OCR & 298 & \CarpValue{95.40}{94.42}{96.29} & \CarpValue{0.939}{0.930}{0.947} & \CarpValue{4.27}{3.75}{4.96} & \CarpValue{0.0323}{0.0268}{0.0386} \\
    \CarpMid
    GPT-6.2 Sol & 298 & \CarpValue{97.94}{97.35}{98.46} & \CarpValue{0.994}{0.993}{0.995} & \CarpValue{1.88}{1.39}{2.43} & \CarpValue{0.0193}{0.0143}{0.0249} \\
    \CarpMid
    Claude Opus 5.5 & 298 & \CarpValue{97.75}{97.16}{98.25} & \CarpValue{0.938}{0.932}{0.945} & \CarpValue{5.29}{4.81}{5.84} & \CarpValue{0.0218}{0.0177}{0.0267} \\
    \CarpMid
    Kimi K3.1 Pro & 293 & \CarpValue{96.88}{96.00}{97.61} & \CarpValue{0.982}{0.979}{0.984} & \CarpValue{2.57}{1.96}{3.36} & \CarpValue{0.0282}{0.0214}{0.0364} \\
    \CarpMid
    DeepSeek V4.1 & 298 & \CarpValue{92.72}{91.67}{93.64} & \CarpValue{0.979}{0.976}{0.982} & \CarpValue{5.68}{4.95}{6.52} & \CarpValue{0.0654}{0.0580}{0.0738} \\
    \CarpMid
    Nemotron 3.5 & 298 & \CarpValue{90.53}{89.25}{91.73} & \CarpValue{0.956}{0.951}{0.960} & \CarpValue{6.66}{5.74}{7.61} & \CarpValue{0.0824}{0.0728}{0.0926} \\
    \CarpBottom
  \end{tabular}
\end{table}%
}

\newcommand{\CarpTableAFive}{%
\begin{table}[!htbp]
  \CarpTableStyle
  \caption{Word error discrimination by document}\label{tab:A5}
  \begin{tabular}{Q{.18}U{.141}U{.186}U{.117}U{.181}U{.195}}
    \CarpTop
    \CarpHead{System} & \CarpHead{$n$ (AUROC)} & \CarpHead{AUROC\CarpUp} & \CarpHead{$n$ (AP)} & \CarpHead{Error AP\CarpUp} & \CarpHead{Error prevalence\newline (\%)} \\
    \CarpMid
    Pulse Ultra OCR & 268 & \CarpValue{0.869}{0.851}{0.885} & 268 & \CarpValue{0.417}{0.386}{0.453} & \CarpValue{5.11}{4.13}{6.15} \\
    \CarpMid
    GPT-6.2 Sol & 188 & \CarpValue{0.736}{0.706}{0.762} & 188 & \CarpValue{0.321}{0.284}{0.364} & \CarpValue{3.26}{2.48}{4.11} \\
    \CarpMid
    Claude Opus 5.5 & 195 & \CarpValue{0.844}{0.819}{0.868} & 195 & \CarpValue{0.388}{0.341}{0.432} & \CarpValue{3.44}{2.70}{4.26} \\
    \CarpMid
    Kimi K3.1 Pro & 228 & \CarpValue{0.707}{0.685}{0.730} & 228 & \CarpValue{0.241}{0.206}{0.275} & \CarpValue{4.01}{3.11}{5.10} \\
    \CarpMid
    DeepSeek V4.1 & 286 & \CarpValue{0.641}{0.622}{0.661} & 286 & \CarpValue{0.231}{0.203}{0.259} & \CarpValue{7.59}{6.66}{8.64} \\
    \CarpMid
    Nemotron 3.5 & 287 & \CarpValue{0.600}{0.582}{0.619} & 287 & \CarpValue{0.220}{0.195}{0.248} & \CarpValue{9.84}{8.59}{11.18} \\
    \CarpBottom
  \end{tabular}
\end{table}%
}

\newcommand{\CarpTableASix}{%
\begin{table}[!htbp]
  \CarpTableStyle
  \caption{Word retention and error rates by document and confidence cutoff}\label{tab:A6}
  \begin{tabular}{Q{.18}U{.141}U{.131}U{.143}U{.131}U{.143}U{.131}}
    \CarpTop
     & \multicolumn{2}{c}{\CarpHead{$t=0.90$}} & \multicolumn{2}{c}{\CarpHead{$t=0.95$}} & \multicolumn{2}{c}{\CarpHead{$t=0.99$}} \\
    \CarpBand
    \CarpHead{System} & \CarpHead{Retained\newline (\%)\CarpUp} & \CarpHead{Retained\newline error (\%)\CarpDown} & \CarpHead{Retained\newline (\%)\CarpUp} & \CarpHead{Retained\newline error (\%)\CarpDown} & \CarpHead{Retained\newline (\%)\CarpUp} & \CarpHead{Retained\newline error (\%)\CarpDown} \\
    \CarpMid
    Pulse Ultra OCR & \CarpValueN{83.58}{80.97}{85.96}{298} & \CarpValueN{1.52}{1.12}{1.99}{294} & \CarpValueN{67.39}{63.97}{70.56}{298} & \CarpValueN{0.96}{0.56}{1.51}{285} & \CarpValueN{33.84}{30.53}{37.20}{298} & \CarpValueN{0.17}{0.08}{0.30}{241} \\
    \CarpMid
    GPT-6.2 Sol & \CarpValueN{99.52}{99.35}{99.67}{298} & \CarpValueN{1.88}{1.37}{2.45}{298} & \CarpValueN{99.03}{98.71}{99.33}{298} & \CarpValueN{1.73}{1.25}{2.26}{298} & \CarpValueN{96.85}{95.98}{97.65}{298} & \CarpValueN{1.30}{0.87}{1.81}{298} \\
    \CarpMid
    Claude Opus 5.5 & \CarpValueN{87.46}{84.34}{90.44}{298} & \CarpValueN{0.93}{0.62}{1.34}{293} & \CarpValueN{73.32}{68.58}{77.57}{298} & \CarpValueN{0.71}{0.29}{1.38}{263} & \CarpValueN{10.49}{7.95}{13.06}{298} & \CarpValueN{0.07}{0.01}{0.14}{97} \\
    \CarpMid
    Kimi K3.1 Pro & \CarpValueN{97.76}{96.65}{98.60}{293} & \CarpValueN{2.56}{1.91}{3.39}{293} & \CarpValueN{94.73}{92.79}{96.30}{293} & \CarpValueN{2.23}{1.62}{3.02}{293} & \CarpValueN{82.81}{79.39}{86.13}{293} & \CarpValueN{1.66}{1.03}{2.50}{280} \\
    \CarpMid
    DeepSeek V4.1 & \CarpValueN{97.87}{96.83}{98.67}{298} & \CarpValueN{6.51}{5.76}{7.39}{298} & \CarpValueN{95.13}{93.49}{96.53}{298} & \CarpValueN{5.91}{5.19}{6.69}{298} & \CarpValueN{72.17}{68.37}{75.62}{298} & \CarpValueN{4.54}{3.60}{5.70}{282} \\
    \CarpMid
    Nemotron 3.5 & \CarpValueN{95.54}{93.45}{97.18}{298} & \CarpValueN{8.46}{7.42}{9.59}{298} & \CarpValueN{79.93}{75.97}{83.75}{298} & \CarpValueN{6.34}{5.33}{7.44}{283} & \CarpValueN{31.56}{27.60}{35.59}{298} & \CarpValueN{4.45}{3.36}{5.76}{213} \\
    \CarpBottom
  \end{tabular}
\end{table}%
}

\newcommand{\CarpTableASeven}{%
\begin{table}[!htbp]
  \CarpTableStyle
  \caption{Word coverage by document}\label{tab:A7}
  \begin{tabular}{Q{.18}U{.110}U{.363}U{.347}}
    \CarpTop
    \CarpHead{System} & \CarpHead{$n$} & \CarpHead{Confidence coverage (\%)\CarpUp} & \CarpHead{Scored coverage (\%)\CarpUp} \\
    \CarpMid
    Pulse Ultra OCR & 298 & \CarpValue{100.00}{100.00}{100.00} & \CarpValue{96.56}{95.72}{97.36} \\
    \CarpMid
    GPT-6.2 Sol & 298 & \CarpValue{100.00}{100.00}{100.00} & \CarpValue{96.41}{95.40}{97.32} \\
    \CarpMid
    Claude Opus 5.5 & 298 & \CarpValue{100.00}{100.00}{100.00} & \CarpValue{97.38}{96.65}{98.05} \\
    \CarpMid
    Kimi K3.1 Pro & 293 & \CarpValue{100.00}{100.00}{100.00} & \CarpValue{96.78}{95.96}{97.54} \\
    \CarpMid
    DeepSeek V4.1 & 298 & \CarpValue{100.00}{100.00}{100.00} & \CarpValue{97.10}{96.30}{97.82} \\
    \CarpMid
    Nemotron 3.5 & 298 & \CarpValue{100.00}{100.00}{100.00} & \CarpValue{98.52}{98.01}{98.97} \\
    \CarpBottom
  \end{tabular}
\end{table}%
}

\newcommand{\CarpTableAEight}{%
\begin{table}[!htbp]
  \CarpTableStyle
  \caption{Block similarity, error prevalence and calibration by document}\label{tab:A8}
  \begin{tabular}{Q{.18}U{.053}U{.145}U{.131}U{.121}U{.177}U{.193}}
    \CarpTop
    \CarpHead{System} & \CarpHead{$n$} & \CarpHead{Mean sim.\newline (\%)\CarpUp} & \CarpHead{Mean $C$} & \CarpHead{ECE (pp)\CarpDown} & \CarpHead{MSE\CarpDown} & \CarpHead{Error prevalence\newline (\%)} \\
    \CarpMid
    Pulse Ultra 3 & 294 & \CarpValue{98.69}{98.26}{99.05} & \CarpValue{0.982}{0.978}{0.986} & \CarpValue{1.46}{1.15}{1.83} & \CarpValue{0.0033}{0.0022}{0.0047} & \CarpValue{5.94}{4.33}{7.80} \\
    \CarpMid
    GPT-6.2 Sol & 297 & \CarpValue{98.99}{98.52}{99.39} & \CarpValue{0.996}{0.995}{0.998} & \CarpValue{0.93}{0.56}{1.39} & \CarpValue{0.0030}{0.0011}{0.0057} & \CarpValue{4.26}{2.87}{5.72} \\
    \CarpMid
    Claude Opus 5.5 & 297 & \CarpValue{99.15}{98.87}{99.38} & \CarpValue{0.934}{0.928}{0.941} & \CarpValue{5.91}{5.33}{6.47} & \CarpValue{0.0079}{0.0063}{0.0096} & \CarpValue{4.17}{2.85}{5.70} \\
    \CarpMid
    Kimi K3.1 Pro & 291 & \CarpValue{98.59}{98.06}{99.04} & \CarpValue{0.981}{0.977}{0.984} & \CarpValue{1.92}{1.51}{2.41} & \CarpValue{0.0046}{0.0025}{0.0079} & \CarpValue{5.65}{4.11}{7.28} \\
    \CarpMid
    DeepSeek V4.1 & 265 & \CarpValue{94.12}{92.67}{95.34} & \CarpValue{0.977}{0.973}{0.980} & \CarpValue{5.45}{4.36}{6.73} & \CarpValue{0.0331}{0.0245}{0.0433} & \CarpValue{14.39}{11.57}{17.14} \\
    \CarpMid
    Nemotron 3.5 & 169 & \CarpValue{41.31}{36.81}{46.02} & \CarpValue{0.964}{0.958}{0.969} & \CarpValue{55.79}{51.27}{60.04} & \CarpValue{0.4233}{0.3843}{0.4631} & \CarpValue{82.94}{77.46}{87.65} \\
    \CarpBottom
  \end{tabular}
\end{table}%
}

\newcommand{\CarpTableANine}{%
\begin{table}[!htbp]
  \CarpTableStyle
  \caption{Block error discrimination by document}\label{tab:A9}
  \begin{tabular}{Q{.18}U{.141}U{.186}U{.117}U{.181}U{.195}}
    \CarpTop
    \CarpHead{System} & \CarpHead{$n$ (AUROC)} & \CarpHead{AUROC\CarpUp} & \CarpHead{$n$ (AP)} & \CarpHead{Error AP\CarpUp} & \CarpHead{Error prevalence\newline (\%)} \\
    \CarpMid
    Pulse Ultra 3 & 102 & \CarpValue{0.833}{0.794}{0.871} & 103 & \CarpValue{0.575}{0.506}{0.647} & \CarpValue{16.95}{12.99}{21.44} \\
    \CarpMid
    GPT-6.2 Sol & 76 & \CarpValue{0.695}{0.633}{0.752} & 77 & \CarpValue{0.511}{0.417}{0.599} & \CarpValue{16.42}{11.86}{21.03} \\
    \CarpMid
    Claude Opus 5.5 & 73 & \CarpValue{0.719}{0.656}{0.773} & 75 & \CarpValue{0.450}{0.367}{0.531} & \CarpValue{16.52}{12.15}{21.31} \\
    \CarpMid
    Kimi K3.1 Pro & 98 & \CarpValue{0.623}{0.568}{0.680} & 99 & \CarpValue{0.368}{0.299}{0.435} & \CarpValue{16.60}{12.80}{20.41} \\
    \CarpMid
    DeepSeek V4.1 & 127 & \CarpValue{0.676}{0.637}{0.717} & 136 & \CarpValue{0.472}{0.414}{0.529} & \CarpValue{28.04}{23.71}{32.20} \\
    \CarpMid
    Nemotron 3.5 & 25 & \CarpValue{0.549}{0.414}{0.689} & 150 & \CarpValue{0.952}{0.927}{0.975} & \CarpValue{93.45}{90.73}{96.28} \\
    \CarpBottom
  \end{tabular}
\end{table}%
}

\newcommand{\CarpTableATen}{%
\begin{table}[!htbp]
  \CarpTableStyle
  \caption{Block retention and error rates by document and confidence cutoff}\label{tab:A10}
  \begin{tabular}{Q{.18}U{.141}U{.131}U{.143}U{.131}U{.143}U{.131}}
    \CarpTop
     & \multicolumn{2}{c}{\CarpHead{$t=0.90$}} & \multicolumn{2}{c}{\CarpHead{$t=0.95$}} & \multicolumn{2}{c}{\CarpHead{$t=0.99$}} \\
    \CarpBand
    \CarpHead{System} & \CarpHead{Retained\newline (\%)\CarpUp} & \CarpHead{Retained\newline error (\%)\CarpDown} & \CarpHead{Retained\newline (\%)\CarpUp} & \CarpHead{Retained\newline error (\%)\CarpDown} & \CarpHead{Retained\newline (\%)\CarpUp} & \CarpHead{Retained\newline error (\%)\CarpDown} \\
    \CarpMid
    Pulse Ultra 3 & \CarpValueN{96.75}{95.28}{98.05}{294} & \CarpValueN{3.94}{2.71}{5.41}{293} & \CarpValueN{92.78}{90.58}{94.87}{294} & \CarpValueN{2.86}{1.96}{3.96}{289} & \CarpValueN{67.51}{63.86}{71.11}{294} & \CarpValueN{0.83}{0.37}{1.44}{265} \\
    \CarpMid
    GPT-6.2 Sol & \CarpValueN{99.51}{98.99}{99.91}{297} & \CarpValueN{4.03}{2.71}{5.48}{297} & \CarpValueN{99.37}{98.85}{99.79}{297} & \CarpValueN{3.91}{2.60}{5.36}{297} & \CarpValueN{95.94}{94.14}{97.45}{297} & \CarpValueN{2.79}{1.73}{3.98}{293} \\
    \CarpMid
    Claude Opus 5.5 & \CarpValueN{84.77}{81.38}{88.15}{297} & \CarpValueN{1.03}{0.63}{1.50}{274} & \CarpValueN{68.98}{64.69}{73.18}{297} & \CarpValueN{0.57}{0.29}{0.92}{256} & \CarpValueN{4.29}{3.16}{5.55}{297} & \CarpValueN{0.08}{0.00}{0.27}{83} \\
    \CarpMid
    Kimi K3.1 Pro & \CarpValueN{97.25}{95.75}{98.45}{291} & \CarpValueN{4.63}{3.32}{6.13}{290} & \CarpValueN{93.77}{91.70}{95.55}{291} & \CarpValueN{3.74}{2.60}{5.02}{288} & \CarpValueN{75.65}{71.85}{79.49}{291} & \CarpValueN{2.41}{1.50}{3.49}{269} \\
    \CarpMid
    DeepSeek V4.1 & \CarpValueN{98.19}{96.73}{99.40}{265} & \CarpValueN{13.11}{10.42}{15.70}{262} & \CarpValueN{93.02}{90.39}{95.44}{265} & \CarpValueN{11.92}{9.33}{14.34}{257} & \CarpValueN{57.28}{53.24}{61.20}{265} & \CarpValueN{5.71}{3.97}{7.74}{229} \\
    \CarpMid
    Nemotron 3.5 & \CarpValueN{96.88}{94.21}{99.05}{169} & \CarpValueN{82.53}{77.04}{87.22}{165} & \CarpValueN{89.18}{84.56}{93.03}{169} & \CarpValueN{83.02}{77.27}{87.87}{157} & \CarpValueN{27.29}{21.92}{32.90}{169} & \CarpValueN{86.58}{78.57}{93.16}{74} \\
    \CarpBottom
  \end{tabular}
\end{table}%
}

\newcommand{\CarpTableAEleven}{%
\begin{table}[!htbp]
  \CarpTableStyle
  \caption{Block coverage by document}\label{tab:A11}
  \begin{tabular}{Q{.19}U{.072}*{3}{U{.246}}}
    \CarpTop
    \CarpHead{System} & \CarpHead{$n$} & \CarpHead{Confidence\newline (\%)\CarpUp} & \CarpHead{Known outcome\newline (\%)\CarpUp} & \CarpHead{Scored\newline (\%)\CarpUp} \\
    \CarpMid
    Pulse Ultra 3 & 298 & \CarpValue{97.22}{96.27}{98.00} & \CarpValue{88.06}{86.14}{89.85} & \CarpValue{88.05}{86.13}{89.83} \\
    \CarpMid
    GPT-6.2 Sol & 298 & \CarpValue{99.99}{99.96}{100.00} & \CarpValue{87.52}{85.58}{89.34} & \CarpValue{87.52}{85.58}{89.34} \\
    \CarpMid
    Claude Opus 5.5 & 298 & \CarpValue{99.87}{99.77}{99.96} & \CarpValue{86.55}{84.29}{88.57} & \CarpValue{86.55}{84.29}{88.57} \\
    \CarpMid
    Kimi K3.1 Pro & 293 & \CarpValue{99.85}{99.61}{99.99} & \CarpValue{83.03}{80.78}{85.15} & \CarpValue{83.03}{80.78}{85.15} \\
    \CarpMid
    DeepSeek V4.1 & 298 & \CarpValue{100.00}{100.00}{100.00} & \CarpValue{36.82}{33.85}{39.62} & \CarpValue{36.82}{33.85}{39.62} \\
    \CarpMid
    Nemotron 3.5 & 298 & \CarpValue{100.00}{100.00}{100.00} & \CarpValue{7.93}{6.56}{9.39} & \CarpValue{7.93}{6.56}{9.39} \\
    \CarpBottom
  \end{tabular}
  \CarpNote{Scoring requires both confidence and a known outcome. Three Pulse Ultra 3 blocks had a known outcome but no confidence score.}
\end{table}%
}

\newcommand{\CarpTableATwelve}{%
\begin{table}[!htbp]
  \CarpTableStyle
  \caption{Pooled ECE under equal-width and adaptive binning}\label{tab:A12}
  \begin{tabular}{Q{.18}U{.169}U{.153}U{.125}U{.249}U{.124}}
    \CarpTop
    \CarpHead{Words} & \CarpHead{Equal-width\newline ECE (pp)\CarpDown} & \CarpHead{Adaptive\newline ECE (pp)\CarpDown} & \CarpHead{Change\newline (pp)} & \CarpHead{95\% CI for change\newline (pp)} & \CarpHead{Adaptive\newline bins} \\
    \CarpMid
    Pulse Ultra OCR & 1.82 & 1.73 & $-0.10$ & \CarpInterval{$-0.23$}{$-0.01$} & 20 \\
    GPT-6.2 Sol & 0.60 & 0.60 & $0.00$ & \CarpInterval{$-0.01$}{$0.24$} & 5 \\
    Claude Opus 5.5 & 3.36 & 3.35 & $0.00$ & \CarpInterval{$-0.08$}{$0.00$} & 9 \\
    Kimi K3.1 Pro & 0.72 & 0.70 & $-0.02$ & \CarpInterval{$-0.08$}{$0.00$} & 5 \\
    DeepSeek V4.1 & 4.69 & 4.69 & $0.00$ & \CarpInterval{$-0.28$}{$0.00$} & 6 \\
    Nemotron 3.5 & 4.17 & 4.17 & $0.00$ & \CarpInterval{$0.00$}{$0.04$} & 9 \\
    \CarpBand
    \CarpHead{Blocks} & \CarpHead{Equal-width\newline ECE (pp)\CarpDown} & \CarpHead{Adaptive\newline ECE (pp)\CarpDown} & \CarpHead{Change\newline (pp)} & \CarpHead{95\% CI for change\newline (pp)} & \CarpHead{Adaptive\newline bins} \\
    \CarpMid
    Pulse Ultra 3 & 0.11 & 0.26 & $+0.15$ & \CarpInterval{$0.00$}{$0.28$} & 18 \\
    GPT-6.2 Sol & 0.29 & 0.27 & $-0.02$ & \CarpInterval{$-0.04$}{$0.00$} & 4 \\
    Claude Opus 5.5 & 4.25 & 4.25 & $0.00$ & \CarpInterval{$0.00$}{$0.00$} & 9 \\
    Kimi K3.1 Pro & 0.39 & 0.64 & $+0.25$ & \CarpInterval{$0.00$}{$0.65$} & 10 \\
    DeepSeek V4.1 & 3.15 & 3.13 & $-0.03$ & \CarpInterval{$-0.10$}{$0.01$} & 7 \\
    Nemotron 3.5 & 51.75 & 51.75 & $0.00$ & \CarpInterval{$0.00$}{$0.00$} & 7 \\
    \CarpBottom
  \end{tabular}
  \CarpNote{Change is adaptive ECE minus equal-width ECE before rounding. Intervals use paired document bootstrap samples.}
\end{table}%
}

\newcommand{\CarpTableAThirteen}{%
\begin{table}[!htbp]
  \CarpTableStyle
  \caption{Block calibration and discrimination on all eligible blocks and on shared one-to-one regions}\label{tab:A13}
  \begin{tabular}{Q{.22}U{.14}U{.16}U{.16}U{.16}U{.16}}
    \CarpTop
    \CarpHead{System} & \CarpHead{All eligible\newline blocks} & \CarpHead{All\newline ECE (pp)\CarpDown} & \CarpHead{Shared\newline ECE (pp)\CarpDown} & \CarpHead{All\newline AUROC\CarpUp} & \CarpHead{Shared\newline AUROC\CarpUp} \\
    \CarpMid
    Pulse Ultra 3 & 10,566 & 0.11 & 0.45 & 0.843 & 0.993 \\
    GPT-6.2 Sol & 8,865 & 0.29 & 0.09 & 0.803 & \CarpNA{} \\
    Claude Opus 5.5 & 10,438 & 4.25 & 2.97 & 0.791 & 0.224 \\
    Kimi K3.1 Pro & 8,630 & 0.39 & 0.82 & 0.671 & \CarpNA{} \\
    DeepSeek V4.1 & 3,273 & 3.15 & 2.17 & 0.712 & 0.681 \\
    Nemotron 3.5 & 781 & 51.75 & 62.10 & 0.483 & 0.298 \\
    \CarpBottom
  \end{tabular}
  \CarpNote{All six systems contributed one block per shared region ($n=146$ across 88 documents). At $\tau=0.95$, GPT and Kimi had no errors, so their shared AUROCs are undefined. Pulse and Claude had only one error each.}
\end{table}%
}

\newcommand{\CarpTableBOne}{%
\begin{table}[!htbp]
\CarpTableStyle\CarpDataRows
\caption{Number of PDFs by document length and sampling cohort.}\label{tab:B1}
\begin{tabular}{Q{.22}U{.13}U{.13}U{.13}U{.13}U{.13}U{.13}}
\CarpTop
\CarpHead{Cohort} & \CarpHead{1 page} & \CarpHead{2 pages} & \CarpHead{3 pages} & \CarpHead{4 pages} & \CarpHead{5 pages} & \CarpHead{Total} \\
\CarpMid
Challenge & 109 & 57 & 31 & 28 & 25 & 250 \\
Control & 27 & 14 & 1 & 7 & 1 & 50 \\
\CarpMid
\textbf{Total} & \textbf{136} & \textbf{71} & \textbf{32} & \textbf{35} & \textbf{26} & \textbf{300} \\
\CarpBottom
\end{tabular}
\end{table}%
}

\newcommand{\CarpTableBTwo}{%
\begin{table}[!htbp]
\CarpTableStyle\CarpDataRows
\caption{The 300 PDFs and 644 pages by source, ordered by number of PDFs~\citep{r15}.}\label{tab:B2}
\begin{tabular}{Q{.29}U{.10}U{.10}U{.02}Q{.29}U{.10}U{.10}}
\CarpTop
\CarpHead{Source} & \CarpHead{PDFs} & \CarpHead{Pages} && \CarpHead{Source} & \CarpHead{PDFs} & \CarpHead{Pages} \\
\CarpMid
UK Government & 38 & 96 && JOSS & 11 & 41 \\
EU Official Journal & 27 & 71 && Royal Society & 8 & 22 \\
PLOS & 23 & 61 && AIP Publishing & 7 & 15 \\
U.S. Federal Register & 21 & 32 && Frontiers & 7 & 26 \\
Wellcome Collection & 18 & 18 && Insee (France) & 7 & 25 \\
Zenodo & 17 & 17 && GNHK & 6 & 6 \\
Library of Congress & 15 & 17 && U.S. Dept. of Energy & 6 & 16 \\
INE (Spain) & 14 & 58 && Wiley & 6 & 15 \\
Istat (Italy) & 14 & 32 && OPenn & 5 & 5 \\
Nationaal Archief & 14 & 14 && Eurostat & 4 & 12 \\
Posit & 13 & 23 && Wikimedia Commons & 4 & 4 \\
Metropolitan Museum of Art & 12 & 12 && U.S. EIA & 3 & 6 \\
\CarpBottom
\end{tabular}
\end{table}%
}

\newcommand{\CarpTableEOne}{%
\begin{table}[!htbp]
  \CarpTableStyle\CarpDataRows
  \caption{Document-level parsing quality and indicative cost per page}\label{tab:E1}
  \begin{tabular}{Q{.250}U{.218}U{.270}U{.262}}
    \CarpTop
    \CarpHead{System} & \CarpHead{Primary parsing\newline score (0--100)\CarpUp} & \CarpHead{Adapted ParseBench-2\newline score (0--100)\CarpUp} & \CarpHead{USD/page\CarpDown} \\
    \CarpMid
    Pulse Ultra 3 & \CarpValue{85.45}{83.68}{87.08} & \CarpValue{79.66}{76.48}{82.72} & \CarpNA{} \\
    GPT-6.2 Sol & \CarpValue{84.16}{82.52}{85.66} & \CarpValue{81.66}{79.09}{84.16} & 0.1109 \\
    Claude Opus 5.5 & \CarpValue{83.50}{81.80}{85.02} & \CarpValue{80.89}{77.72}{83.63} & 0.3170 \\
    Kimi K3.1 Pro & \CarpValue{76.54}{74.26}{78.76} & \CarpNA{} & 0.1856 \\
    DeepSeek V4.1 Flash & \CarpValue{56.85}{53.54}{59.73} & \CarpNA{} & 0.0122 \\
    Nemotron 3.5 Super VL & \CarpValue{56.98}{55.39}{58.47} & \CarpNA{} & 0.0136 \\
    \CarpBottom
  \end{tabular}
  \CarpNote{Both scores use 298 documents, including 108 pages for layout. Brackets give 95\% intervals from 1,000 document bootstrap samples. We divide recorded costs, including retries and failures with available usage data, by 644 attempted pages. A dash marks an unavailable score or cost.}
\end{table}%
}

\newcommand{\CarpTableETwo}{%
\begin{table}[!htbp]
  \CarpTableStyle\CarpTextRows
  \caption{Settings for Pulse Ultra 3 and Pulse Ultra OCR}\label{tab:E2}
  \begin{tabular}{Q{.23}Q{.20}Q{.57}}
    \CarpTop
    \CarpHead{System} & \CarpHead{Parameter} & \CarpHead{Setting} \\
    \CarpMid
    Pulse Ultra 3 & Configuration & Default settings \\
    \CarpMid
    Pulse Ultra OCR & Configuration & OCR mode, 200 DPI \\
    \CarpBottom
  \end{tabular}
\end{table}%
}
\newcommand{\CarpTableEThree}{%
\begin{table}[!htbp]
  \CarpTableStyle\CarpTextRows
  \caption{Per-page model requests for GPT and Claude}\label{tab:E3}
  \begin{tabular}{Q{.26}Q{.36}Q{.38}}
    \CarpTop
    \CarpHead{Parameter} & \CarpHead{GPT-6.2 Sol} & \CarpHead{Claude Opus 5.5} \\
    \CarpMid
    Model ID & \texttt{gpt-6.2-sol} & \texttt{claude-opus-5-5} \\
    API & OpenAI Responses & Anthropic Messages (2026-10-21) \\
    Image handling & Original detail & Reject oversized images \\
    Effort & Medium & Medium \\
    Output limit & 128,000 tokens & 128,000 tokens \\
    Temperature & Unspecified & Unspecified \\
    Response format & Strict JSON schema & JSON schema \\
    \CarpBottom
  \end{tabular}
  \CarpNote{The other three models used the same 128,000-token limit via OpenRouter. DeepInfra served Kimi (BF16) and DeepSeek (FP8) with high reasoning effort. Crusoe served Nemotron (BF16) with reasoning enabled.}
\end{table}%
}

\newcommand{\CarpTableFOne}{%
\begin{table}[!htbp]
  \CarpTableStyle\CarpDataRows
  \caption{Word coverage and confidence under four scoring rules}\label{tab:F1}
  \begin{tabular}{Q{.204}U{.122}U{.112}U{.092}U{.114}U{.11}U{.11}U{.136}}
    \CarpTop
    \multicolumn{1}{l}{} & \multicolumn{2}{c}{\CarpHead{All outputs}} & \multicolumn{5}{c}{\CarpHead{Words scored by all four rules}} \\
    \CarpBand
    \CarpHead{Scoring rule} & \CarpHead{Scored\newline outputs} & \CarpHead{Scored\newline cov. (\%)\CarpUp} & \CarpHead{ECE\newline (pp)\CarpDown} & \CarpHead{AUROC\CarpUp} & \CarpHead{Error\newline AP\CarpUp} & \CarpHead{MSE\CarpDown} & \CarpHead{Retained\newline error (\%)\CarpDown} \\
    \CarpMid
    \CarpRuleGroup{Pulse Ultra OCR}{228{,}792}
    \hspace{4pt}Pulse & 234,350 & 96.16 & 1.86 & 0.912 & 0.366 & 0.0182 & 0.42 \\
    \hspace{4pt}OmniDocBench & 228,794 & 93.88 & 1.41 & 0.861 & 0.299 & 0.0224 & 0.83 \\
    \hspace{4pt}ParseBench-2 & 229,984 & 94.37 & 2.64 & 0.915 & 0.299 & 0.0135 & 0.25 \\
    \hspace{4pt}Omni Parse Bench & 233,961 & 96.00 & 1.52 & 0.773 & 0.267 & 0.0451 & 2.86 \\
    \CarpMid
    \CarpRuleGroup{GPT-6.2 Sol}{229{,}438}
    \hspace{4pt}Pulse & 236,293 & 95.90 & 0.32 & 0.766 & 0.134 & 0.0079 & 0.69 \\
    \hspace{4pt}OmniDocBench & 229,450 & 93.12 & 1.37 & 0.686 & 0.098 & 0.0182 & 1.73 \\
    \hspace{4pt}ParseBench-2 & 230,513 & 93.55 & 0.27 & 0.708 & 0.078 & 0.0074 & 0.67 \\
    \hspace{4pt}Omni Parse Bench & 235,739 & 95.67 & 3.64 & 0.594 & 0.083 & 0.0407 & 4.01 \\
    \CarpMid
    \CarpRuleGroup{Claude Opus 5.5}{225{,}685}
    \hspace{4pt}Pulse & 231,640 & 97.22 & 3.33 & 0.912 & 0.160 & 0.0116 & 0.22 \\
    \hspace{4pt}OmniDocBench & 225,701 & 94.73 & 2.79 & 0.831 & 0.112 & 0.0167 & 0.62 \\
    \hspace{4pt}ParseBench-2 & 226,756 & 95.17 & 3.87 & 0.865 & 0.074 & 0.0082 & 0.17 \\
    \hspace{4pt}Omni Parse Bench & 231,112 & 97.00 & 0.41 & 0.690 & 0.113 & 0.0394 & 2.90 \\
    \CarpBottom
  \end{tabular}
\end{table}%
}

\newcommand{\CarpTableFTwo}{%
\begin{table}[!htbp]
  \CarpTableStyle\CarpDataRows
  \caption{Block confidence under three partial-credit rules ($\tau=0.95$)}\label{tab:F2}
  \begin{tabular}{Q{.204}U{.122}U{.112}U{.092}U{.114}U{.11}U{.11}U{.136}}
    \CarpTop
    \multicolumn{1}{l}{} & \multicolumn{2}{c}{\CarpHead{All outputs}} & \multicolumn{5}{c}{\CarpHead{Blocks scored by all four rules}} \\
    \CarpBand
    \CarpHead{Scoring rule} & \CarpHead{Scored\newline outputs} & \CarpHead{Scored\newline cov. (\%)\CarpUp} & \CarpHead{ECE\newline (pp)\CarpDown} & \CarpHead{AUROC\CarpUp} & \CarpHead{Error\newline AP\CarpUp} & \CarpHead{MSE\CarpDown} & \CarpHead{Retained\newline error (\%)\CarpDown} \\
    \CarpMid
    \CarpRuleGroup{Pulse Ultra 3}{10{,}565}
    \hspace{4pt}Pulse & 10,566 & 88.12 & 0.11 & 0.843 & 0.343 & 0.0025 & 2.04 \\
    \hspace{4pt}OmniDocBench & 10,566 & 88.12 & 0.37 & 0.813 & 0.315 & 0.0043 & 3.11 \\
    \hspace{4pt}ParseBench-2 & 10,566 & 88.12 & 0.48 & 0.865 & 0.372 & 0.0044 & 3.79 \\
    \CarpMid
    \CarpRuleGroup{GPT-6.2 Sol}{8{,}864}
    \hspace{4pt}Pulse & 8,865 & 87.04 & 0.29 & 0.802 & 0.230 & 0.0009 & 1.95 \\
    \hspace{4pt}OmniDocBench & 8,865 & 87.04 & 0.94 & 0.626 & 0.138 & 0.0032 & 5.22 \\
    \hspace{4pt}ParseBench-2 & 8,865 & 87.04 & 0.73 & 0.716 & 0.139 & 0.0039 & 3.06 \\
    \CarpMid
    \CarpRuleGroup{Claude Opus 5.5}{10{,}435}
    \hspace{4pt}Pulse & 10,438 & 88.49 & 4.24 & 0.791 & 0.141 & 0.0050 & 0.70 \\
    \hspace{4pt}OmniDocBench & 10,438 & 88.49 & 3.56 & 0.759 & 0.153 & 0.0063 & 2.58 \\
    \hspace{4pt}ParseBench-2 & 10,438 & 88.49 & 4.13 & 0.836 & 0.151 & 0.0052 & 0.81 \\
    \CarpBottom
  \end{tabular}
\end{table}%
}

\newcommand{\CarpTableFThree}{%
\begin{table}[!htbp]
  \CarpTableStyle\CarpDataRows
  \caption{Block discrimination and retained error when success requires full credit}\label{tab:F3}
  \begin{tabular}{Q{.18}*{4}{U{.099}U{.106}}}
    \CarpTop
    \multicolumn{1}{l}{} & \multicolumn{2}{c}{\CarpHead{Pulse}} &
    \multicolumn{2}{c}{\CarpHead{OmniDocBench}} &
    \multicolumn{2}{c}{\CarpHead{ParseBench-2}} &
    \multicolumn{2}{c}{\CarpHead{Omni Parse Bench}} \\
    \CarpBand
    \CarpHead{System} & \CarpHead{AUROC\CarpUp} & \CarpHead{Retained\newline error (\%)\CarpDown} & \CarpHead{AUROC\CarpUp} & \CarpHead{Retained\newline error (\%)\CarpDown} & \CarpHead{AUROC\CarpUp} & \CarpHead{Retained\newline error (\%)\CarpDown} & \CarpHead{AUROC\CarpUp} & \CarpHead{Retained\newline error (\%)\CarpDown} \\
    \CarpMid
    Pulse Ultra 3 & 0.818 & 9.81 & 0.811 & 8.28 & 0.859 & 5.78 & 0.820 & 9.03 \\
    GPT-6.2 Sol & 0.665 & 10.04 & 0.602 & 11.40 & 0.703 & 5.04 & 0.611 & 12.22 \\
    Claude Opus 5.5 & 0.787 & 4.82 & 0.723 & 6.38 & 0.835 & 1.15 & 0.688 & 8.97 \\
    \CarpBottom
  \end{tabular}
  \CarpNote{We use the shared blocks in Table~\ref{tab:F2}. Success requires a correctness value of 1 for the three continuous
  rules or a passing \texttt{verbatim} test for Omni Parse Bench. The confidence cutoff remains $C\ge 0.95$.}
\end{table}%
}

\newcommand{\CarpFlow}{%
\begin{tikzpicture}[x=1pt,y=1pt,>=Stealth,
  box/.style={draw=PulseLine,fill=PulseTint!52,minimum height=33pt,inner sep=0pt,align=center},
  title/.style={font=\sffamily\bfseries\footnotesize,text=PulseNavy},
  sub/.style={font=\sffamily\footnotesize,text=PulseNavy},
  pathline/.style={draw=PulseBlue,line width=.72pt,-{Stealth[length=3.8pt,width=3.4pt]}}]
  \node[box,minimum width=89pt] (source) at (45,0) {};
  \node[box,minimum width=108pt] (match) at (172,0) {};
  \node[box,minimum width=110pt,fill=PulseBlue,draw=PulseBlue] (pair) at (312,0) {};
  \node[title] at (45,6) {Parser output $U_d$};
  \node[sub] at (45,-6) {Text, boxes, scores};
  \node[title] at (172,6) {Match and score};
  \node[sub] at (172,-6) {Ground truth $G_d$};
  \node[title,text=white] at (312,6) {Evaluate confidence};
  \node[sub,text=white] at (312,-6) {Pair $C_u$ with $Y_u$};
  \draw[pathline] (source.east) -- node[above=1pt,midway,inner sep=0pt,text=PulseNavy,font=\footnotesize] {$V_d$} (match.west);
  \draw[pathline] (match.east) -- node[above=1pt,midway,inner sep=0pt,text=PulseNavy,font=\footnotesize] {$Y_u$} (pair.west);
  \draw[pathline,rounded corners=3pt] (source.south) -- (45,-32) -- (312,-32) -- (pair.south);
  \node[sub,fill=white,inner xsep=5pt,inner ysep=1pt] at (178,-32) {Reported confidence $C_u$};
\end{tikzpicture}}

\newcommand{\CarpDiagram}{%
  \par\addvspace{5pt}\noindent
  \begin{minipage}{\linewidth}
  \centering
  \CarpFlow\par
  \captionsetup{skip=4pt,hypcap=false}
  \captionof{figure}{CaRP withholds confidence scores until it has assigned a correctness outcome to each output.}\label{fig:workflow}
  \end{minipage}\par\addvspace{9pt}}
\newcounter{carpalgorithm}
\newcommand{\CarpStep}[3]{%
  \noindent\hangindent=\dimexpr 1.8em+#2\relax\hangafter=1%
  \makebox[1.25em][r]{\textcolor{PulseBlue}{\sffamily\footnotesize #1}}\hspace{.55em}%
  \hspace*{#2}#3\par}
\newcommand{\CarpAlgorithm}{%
  \par\addvspace{6pt}\noindent
  \begin{minipage}{\linewidth}
    \refstepcounter{carpalgorithm}\label{alg:eval}
    \small\setlength{\parskip}{2.1pt}\setlength{\parindent}{0pt}
    {\color{PulseBlue}\hrule height 1.05pt}\vspace{4pt}
    \textbf{Algorithm \thecarpalgorithm}\quad Evaluating word or block confidence for one parser\par
    \textbf{Input}\enspace Documents $\mathcal D$ with parser outputs $U_d$ and ground truth $G_d$, level $\ell$ (word or block),
    \textsc{MatchAndScore}, confidence bins, cutoff $t$ and block similarity threshold $\tau$.\par
    \textbf{Output}\enspace Coverage, ECE, AUROC, retention, retained error rate, share of errors missed, and 95\% intervals.\par
    \vspace{2pt}{\color{PulseLine}\hrule height .65pt}\vspace{1.5pt}
    \CarpStep{1}{0pt}{\textbf{for each} document $d\in\mathcal D$ \textbf{do}}
    \CarpStep{2}{1em}{$V_d\gets$ a copy of $U_d$ with all confidence fields removed}
    \CarpStep{3}{1em}{$Y_d\gets\textsc{MatchAndScore}(V_d,G_d,\ell)$, one outcome $Y_u$ per output\hfill(Algorithm~\ref{alg:match}, Appendix~\ref{app:D})}
    \CarpStep{4}{1em}{\textbf{for each} output $u\in U_d$ \textbf{do}}
    \CarpStep{5}{2em}{$A_u\gets\ind\{C_u\text{ is present, finite, and in }[0,1]\}\qquad K_u\gets\ind\{Y_u\ne\bot\}$}
    \CarpStep{6}{2em}{\textbf{if} $K_u=1$ \textbf{then} $E_u\gets\ind\{Y_u=0\}$ for words or $\ind\{Y_u<\tau\}$ for blocks.}
    \CarpStep{7}{0pt}{Compute the three coverage fractions over all $M$ returned outputs (Section~\ref{sec:4.3}).}
    \CarpStep{8}{0pt}{Pool eligible outputs across documents. Set $\mathcal S\gets\{u\mid A_uK_u=1\}$ and $N\gets|\mathcal S|$.}
    \CarpStep{9}{0pt}{On $\mathcal S$, compute ECE from $(C_u,Y_u)$, AUROC from $(C_u,1-E_u)$, and $\widehat q(t),\widehat R(t),\widehat R_{\mathrm{miss}}(t)$ (Section~\ref{sec:4.4}).}
    \CarpStep{10}{0pt}{Repeat lines 7--9 on 1,000 samples of $|\mathcal D|$ documents drawn with replacement. Count each draw, including repeats, and take percentile intervals (Appendix~\ref{app:B.3}).}
    \vspace{4pt}{\color{PulseBlue}\hrule height .8pt}
  \end{minipage}\par\addvspace{5pt}}

\newcommand{\CarpScoreAlgorithm}{%
  \par\addvspace{6pt}\noindent
  \begin{minipage}{\linewidth}
    \refstepcounter{carpalgorithm}\label{alg:match}
    \small\setlength{\parskip}{1.7pt}\setlength{\parindent}{0pt}
    {\color{PulseBlue}\hrule height 1.05pt}\vspace{4pt}
    \textbf{Algorithm \thecarpalgorithm}\quad \textsc{MatchAndScore} for one document\hfill(Algorithm~\ref{alg:eval}, line 3)\par
    \textbf{Input}\enspace Outputs $V_d$ without confidence scores, ground truth $G_d$, and level $\ell$ (word or block).\par
    \textbf{Rules}\enspace Fix the normalization, matching and scoring rules in advance (alternatives in Appendix~\ref{app:F}).\par
    \textbf{Output}\enspace One correctness outcome $Y_u$ for each output, with $\bot$ for unknown outcomes.\par
    \vspace{2pt}{\color{PulseLine}\hrule height .65pt}\vspace{1.5pt}
    \CarpStep{1}{0pt}{Normalize the text in $V_d$ and $G_d$, preserving output identifiers and locations.}
\CarpStep{2}{0pt}{Align words or match block spans. Initialize $Y_u\gets\bot$ for all outputs.}
    \CarpStep{3}{0pt}{\textbf{for each} output $u$ in $V_d$ \textbf{do}}
    \CarpStep{4}{1em}{\textbf{if} $\ell=\mathrm{word}$ and $u$ is in scope with at least one token \textbf{then}}
    \CarpStep{5}{2em}{\textbf{if} $u$ is a confirmed insertion or has a known token error \textbf{then} $Y_u\gets 0$}
    \CarpStep{6}{2em}{\textbf{else if} every token earns credit under the chosen rule \textbf{then} $Y_u\gets 1$}
\CarpStep{7}{1em}{\textbf{else if} block $u$ belongs to a matched span with ground-truth text $g_u$ \textbf{then} $Y_u\gets 1-e(x_u,g_u)$}
    \CarpStep{8}{0pt}{\textbf{return} $Y_d=(Y_u)_{u\in V_d}$ indexed by the original output identifiers.}
    \vspace{4pt}{\color{PulseBlue}\hrule height .8pt}
  \end{minipage}\par\addvspace{4pt}}

\newcommand{\CarpFigureOne}{%
\begin{figure}[!htbp]
  \centering
  \includegraphics[width=\linewidth]{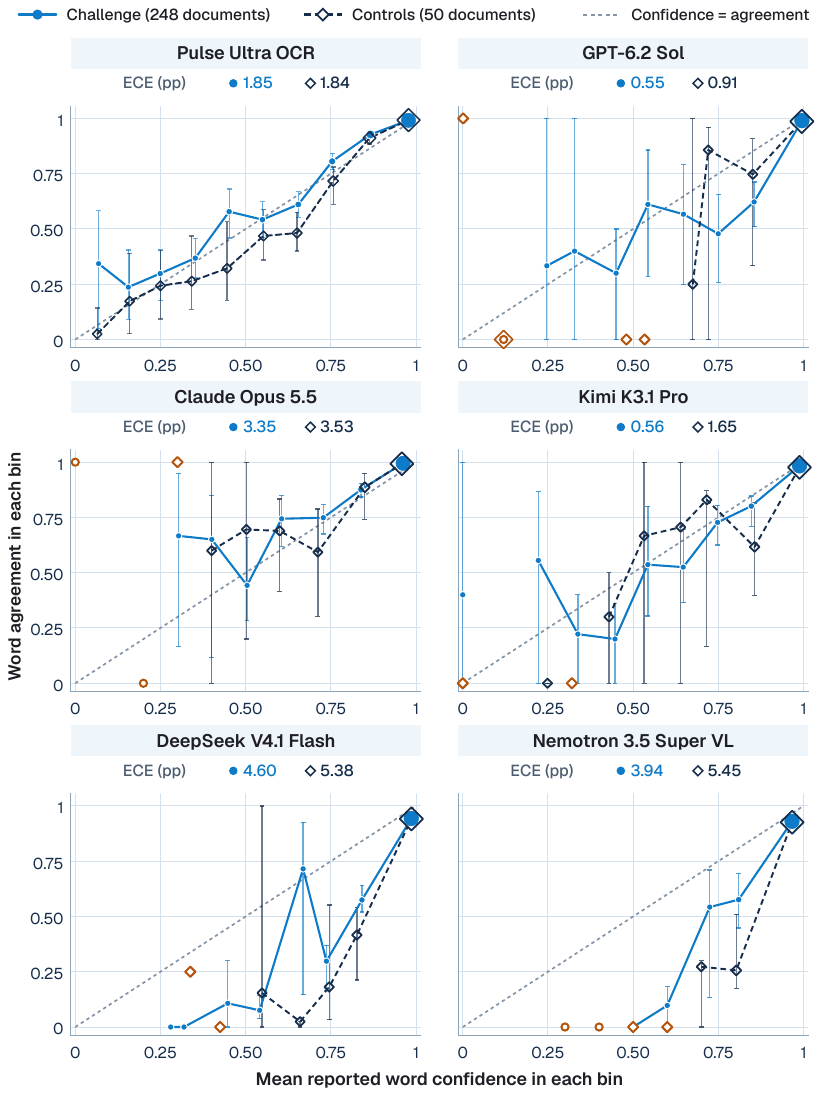}
  \caption{Word confidence and agreement by bin. Circles show challenge documents and diamonds
show controls. Orange outlines mark bins drawn from a single document. Marker size reflects
the share of scored words. Vertical bars show 95\% document-bootstrap intervals for bins with
at least two documents. Points below the diagonal indicate overconfidence.}\label{fig:1}
\end{figure}}

\newcommand{\CarpFigureTwo}{%
\begin{figure}[!htbp]
  \centering
  \includegraphics[width=\linewidth]{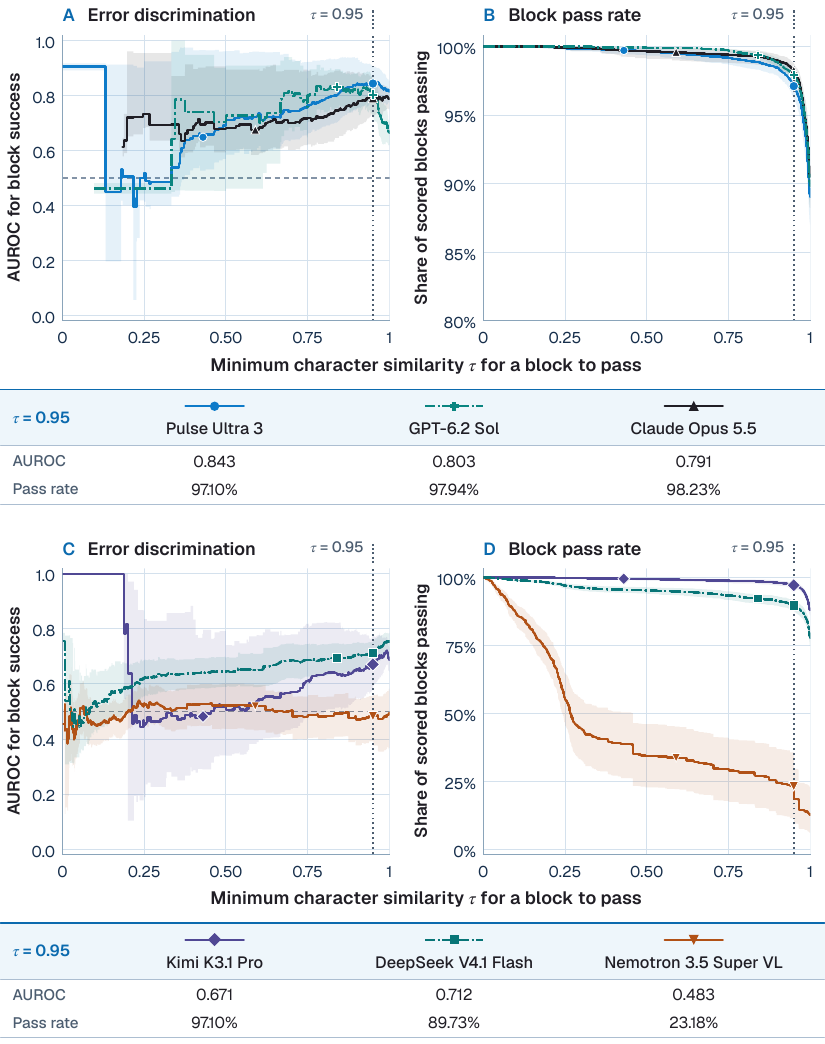}
  \caption{Block correctness as the similarity threshold $\tau$ varies. Panels A and C show
AUROC where both outcomes occur. The dashed line marks chance. Panels B and D show pass
rates on scales of 80--100\% and 0--100\%, respectively. Dotted lines mark $\tau=0.95$.
Bands show pointwise 95\% document-bootstrap intervals where defined.}\label{fig:2}
\end{figure}}

\newcommand{\CarpFigureThree}{%
\begin{figure}[!htbp]
  \centering
  \includegraphics[width=\linewidth]{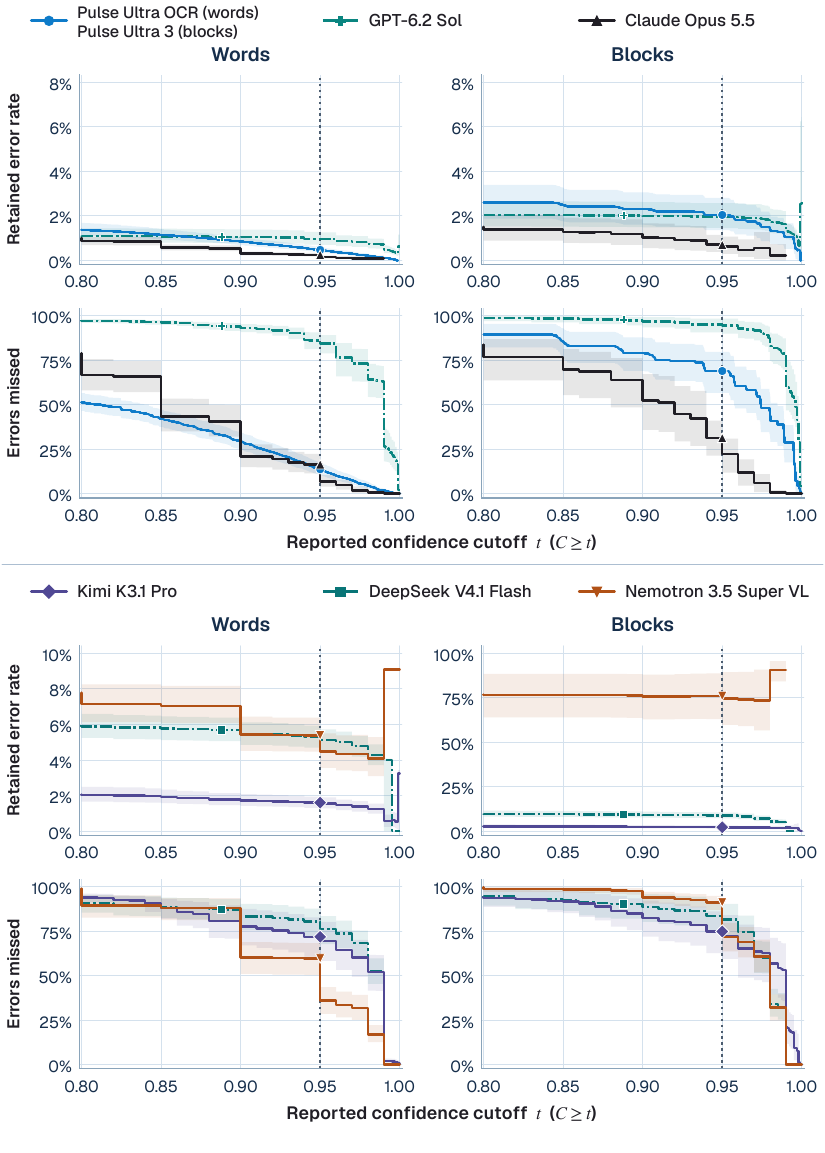}
  \caption{Effect of the confidence cutoff $t$. For each group of systems, the upper
row shows the error rate among retained outputs ($C\ge t$), and the lower row shows the
share of all observed errors that bypass review. Retained error rates use different vertical
scales and are undefined when no outputs remain. Blocks fail below $\tau=0.95$. Dotted
lines mark $t=0.95$. Bands show pointwise 95\% document-bootstrap intervals where defined.}\label{fig:3}
\end{figure}}

\newcommand{\CarpFigureFOne}{%
\begin{figure}[!htbp]
  \centering
  \includegraphics[width=\linewidth]{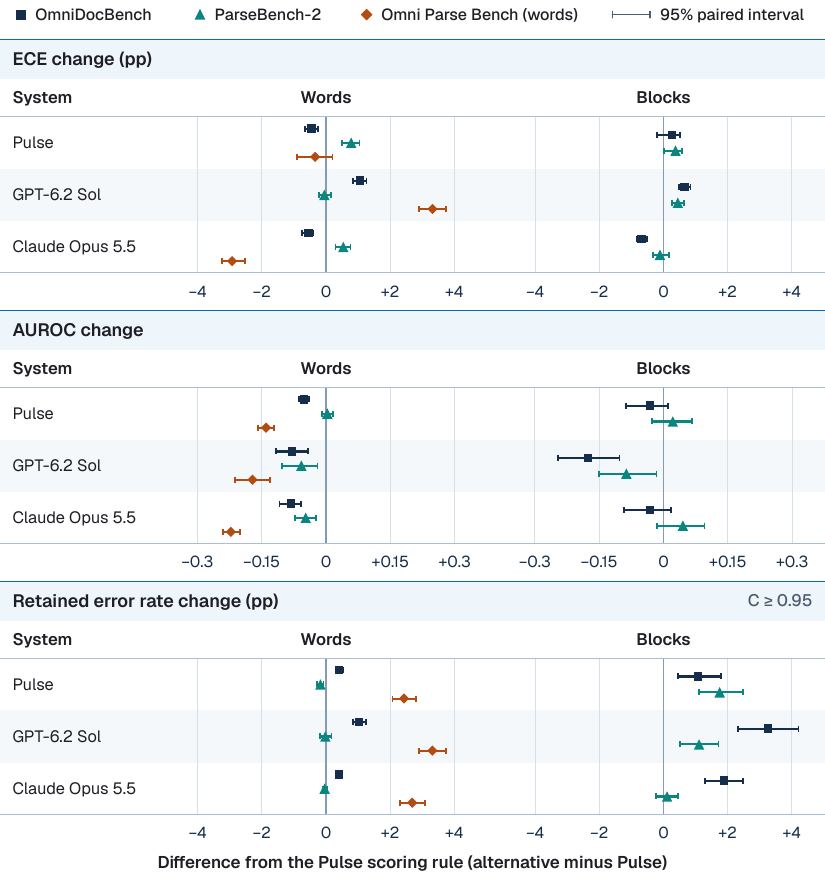}
  \caption{Change from the default correctness rule (Pulse) on shared outputs. The Pulse
row shows Ultra OCR for words and Ultra 3 for blocks. Bars show paired 95\% percentile
intervals. ECE and retained error differences are in percentage points.}\label{fig:F1}
\end{figure}}

\newcommand{\CarpFigureFTwo}{%
\begin{figure}[!htbp]
  \centering
  \includegraphics[width=\linewidth]{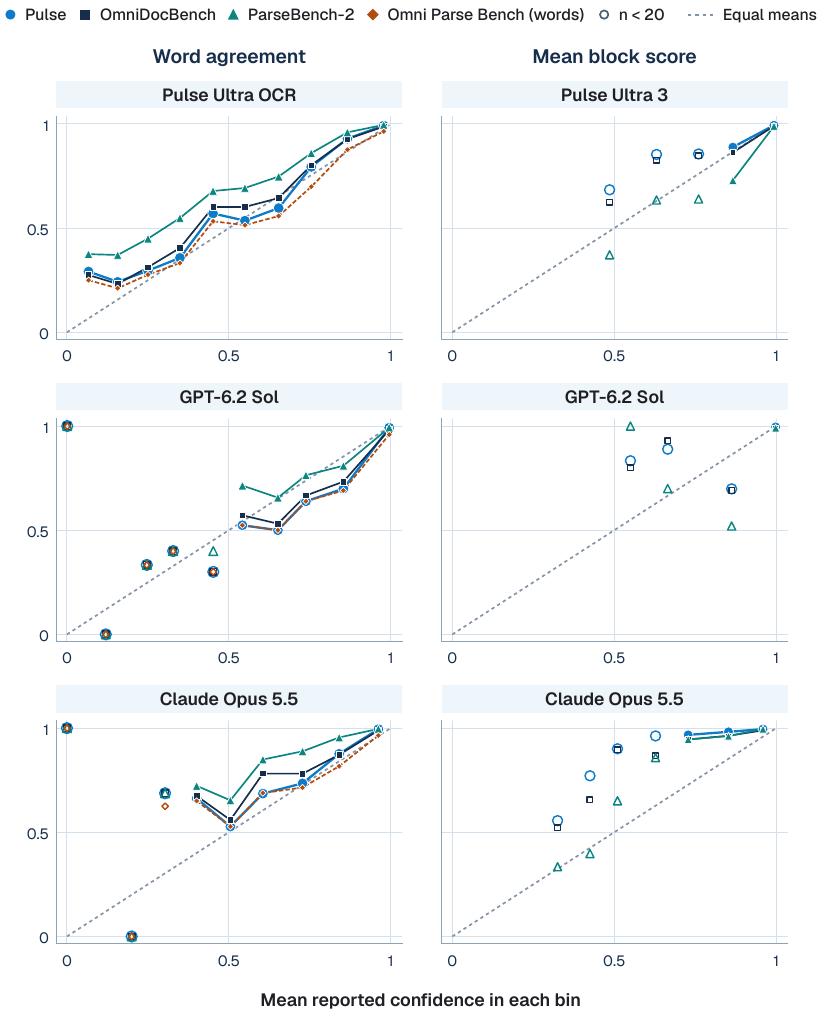}
  \caption{Reliability for words (left) and blocks (right). Within each bin, all correctness rules
use the same outputs. Hollow markers indicate fewer than 20 outputs.}\label{fig:F2}
\end{figure}}

\title{CaRP: Confidence and Reliability in Parsing\\[3pt]
  {\large A Benchmark for Word and Block Confidence in Document Parsing}}
\author{Morgan Fung\qquad Mohammed Wazir Adain\qquad Ritvik Pandey\\[2pt]
  \normalfont Pulse AI\\[1pt]
  \normalfont\small\texttt{\{\href{mailto:morgan@runpulse.com}{morgan},
    \href{mailto:adain@runpulse.com}{adain},
    \href{mailto:ritvik@runpulse.com}{ritvik}\}@runpulse.com}}

\begin{document}
\maketitle
\begin{abstract}
Document parsers can achieve high overall accuracy while still making errors in individual words and
blocks. Confidence scores are intended to indicate the reliability of these predictions. Despite
this, well-calibrated scores can still provide little information about which predictions are wrong.
We introduce CaRP (Confidence and Reliability in Parsing), a benchmark for evaluating calibration,
error discrimination, and high-confidence errors at the word and block levels. We define the
correctness target used to evaluate each confidence score and specify which parsed outputs are
included in our analysis. We ran two specialized parsers and five prompted vision-language
models on 300 PDFs (644 pages). We analyze 298 PDFs (638 pages) with responses from
all seven systems on every page. We assess each word by comparing it with the aligned ground-truth text.
For blocks, we use normalized character similarity for calibration and apply a similarity threshold
to identify errors. For one parser, a confidence cutoff of 0.95 flagged 24.45\% of scored
words for review and missed 13.75\% of observed word errors. For another, the same cutoff
flagged 0.43\% of scored words and missed 86.22\% of observed word errors.
\end{abstract}


\section{Introduction}\label{sec:1}

A parser can transcribe most of a page correctly and still assign high confidence to a word it gets
wrong. When ground truth is unavailable, confidence scores are meant to guide a reviewer to which parts of a
page should receive a second look.

Consider a weather forecaster who predicts a 30\% chance of rain every day. If it rains on 30\%
of those days, the forecaster is perfectly calibrated. Yet the forecast offers no guidance about
which days to carry an umbrella. Similarly, a parser that assigns every word the same confidence
can be perfectly calibrated while offering no guidance about which words to review.

We evaluate confidence separately for words and blocks. For words, we define confidence as the
probability that the parser transcribed the whole word correctly. A
block is a region that the parser returns as one unit, such as a heading or a paragraph. A paragraph
with one wrong word can still be largely accurate, so our default target for block confidence is the expected
character similarity between its transcription and the ground truth. If one parser assigns a single confidence
score to a paragraph and another scores each line separately, their scores cover different spans of
text and cannot be compared one to one.

We evaluate each reported score as an estimate of the corresponding correctness target. We
determine correctness from the ground truth without using confidence scores and assess
full-document parsing accuracy separately.

\Needspace{4\baselineskip}
We thus make three contributions.

\begin{enumerate}[leftmargin=1.8em,topsep=3pt,itemsep=2pt,parsep=0pt]
  \item We formally define confidence for document parsing and instantiate it at the word and block levels
by specifying what it means for each output to be correct.
  \item We provide an evaluation methodology for word and block confidence that reports scored
coverage alongside calibration, error discrimination, and high-confidence error rates. The
methodology is agnostic to how confidence is estimated and to the choice of matching and scoring
rules. We specify a common set of rules for the main comparison.
  \item We curate a collection of documents and use it to evaluate confidence signals
from specialized parsers and prompted vision-language models.
\end{enumerate}

CaRP contains 300 PDFs, including forms, scientific tables and handwritten documents.
We compare full-document parsing quality for one specialized parser and five prompted
vision-language models. We evaluate six systems for word confidence and six for block confidence.
We measure agreement against human-reviewed region annotations
(Section~\ref{sec:5.2}).

\section{Related work}\label{sec:2}

Document parsing benchmarks use ground-truth annotations to measure how faithfully a parser
reproduces a page. OmniDocBench~\citep{r9} evaluates text recognition, table structure, and reading
order. ParseBench~\citep{r10} evaluates how well parsers preserve the structure and meaning of
document content, while ParseBench-2~\citep{r22} additionally accounts for the severity of parsing
errors. When a new page is parsed, ground truth is rarely available to identify passages that
need review. Work on OCR has examined whether the engine's own confidence scores can serve this
purpose. Hemmer et al.~\citep{r8} found that adding those scores to the recognized text could
improve a detector's ability to locate transcription errors.

Tian et al.~\citep{r11} compared the confidence that language models expressed in their answers
with the probabilities the models assigned to those answers. In document extraction, Roy et
al.~\citep{r23} introduced ConfBench to evaluate how reliably seven vision-language models
estimated whether they had extracted invoice fields correctly. For two open-weight models, they
also compared reported confidence with estimates derived from token probabilities. CaRP evaluates
confidence in the transcription of individual words and text blocks across the page.

\section{Defining confidence}\label{sec:3}

\begingroup
\setlength{\fboxsep}{6pt}%
\setlength{\fboxrule}{0.4pt}%
\noindent\fbox{\parbox{\dimexpr\linewidth-2\fboxsep-2\fboxrule\relax}{%
  We formally define \textbf{ideal confidence} as \emph{expected correctness} given the evidence
  available to the parser when it assigns the score. What counts as correct is therefore a design choice.%
}}\par
\endgroup

For a word, we ask whether the entire word agrees with the aligned ground truth after
normalization. A single incorrect character makes the word incorrect. Further errors do not
change this binary outcome.
The expected value of a binary outcome is the probability that it equals one, so ideal word
confidence is the probability of whole-word correctness given the parser's evidence. Depending on
the parser, this evidence may include the word's appearance in the page image, the text and bounding
boxes of nearby words, and internal signals such as token probabilities. It excludes the
ground-truth annotations.

For a block, a binary exact-match criterion fails to capture the extent of transcription errors. A
paragraph with a single typo receives the same score as one transcribed entirely incorrectly. We
therefore award partial credit using normalized character similarity to the ground truth. Ideal
block confidence is the expected value of that similarity given the evidence available to the
parser.

\subsection{Word and block correctness}\label{sec:3.1}

For each evaluation, we specify the parser, the unit of evaluation (word or block), the document
subset, and the text normalization and matching rules.

Let $u$ denote a word or block returned by the parser. We denote its original text by
$x_u^{\mathrm{raw}}$, its reported confidence by $C_u$, and its bounding box, when available, by
$b_u$. Given a normalization function $\mathcal{N}$, we define the normalized text as
\[
  x_u = \mathcal{N}(x_u^{\mathrm{raw}}).
\]

A confidence score is valid if it is a finite number in $[0,1]$. Words or blocks with missing or
invalid scores remain in the coverage denominator but do not contribute to confidence metrics.

Let $Q$ denote the distribution of eligible outputs for a given parser, document collection, and
evaluation level. All expectations and probabilities in this section are taken with respect to $Q$.
Appendix~\ref{app:C.1} provides its formal definition.

\CarpDefinition{Correctness targets}

\textbf{(a) Words.} For a word record $u$, let $Y_u^{\mathrm{w}}\in\{0,1,\bot\}$ denote the
word-level correctness target. We compare the normalized word with the ground-truth text
assigned by the alignment procedure (Section~\ref{sec:4.1}).
\[
  Y_u^{\mathrm{w}}=\begin{cases}
    1 & \text{if the whole word matches the ground truth,}\\
    0 & \text{if the word differs from the ground truth or is confirmed to be extra,}\\
    \bot & \text{if the ground truth or alignment is insufficient to decide.}
  \end{cases}
\]

\textbf{(b) Blocks.} For a block record $u$, let $Y_u^{\mathrm{b}}\in[0,1]\cup\{\bot\}$ denote the
block-level correctness target. For a matched block, let $x_u$ and $g_u$ be the normalized
prediction and ground-truth text for the matched span, which may cover several blocks
(Section~\ref{sec:4.2}). CaRP permits any normalized block error function $e$ satisfying
\[
  e_u = e(x_u,g_u)\in[0,1],
\]
where zero denotes perfect agreement and larger values indicate greater error under the chosen
scoring criterion. When correctness can be determined, we define
\[
  Y_u^{\mathrm{b}} = 1-e_u.
\]

We assign $\bot$ when the ground truth or matching procedure provides insufficient evidence to
evaluate the block.

\subsection{Ideal confidence and calibration}\label{sec:3.2}

\CarpDefinition{Ideal confidence} For an eligible output, let $Y$ denote the correctness target
defined in Definition~\ref{def:1}, and let $S$ denote the evidence available to the parser's
confidence estimator at inference time, excluding the ground-truth annotations. A confidence
function $c$ maps this evidence to the reported confidence $C=c(S)\in[0,1]$. For output $u$ with
evidence $s_u$, this gives
\[
  C_u=c(s_u).
\]

We define ideal confidence $c^*(s)$ as the expected correctness given the available evidence.
\[
  c^*(s)=\mathbb E[Y\mid S=s].
\]

Equivalently, among all measurable confidence functions $f$ taking values in $[0,1]$, the ideal
confidence function minimizes expected squared error~\citep{r2}.
\[
  c^* \in \underset{f}{\arg\min}\;\mathbb E\!\left[(f(S)-Y)^2\right].
\]

Appendix~\ref{app:C.2} provides the proof.

For words, ideal confidence is the probability of whole-word agreement,
\[
  c^*(s)=\mathbb P(Y^{\mathrm w}=1\mid S=s).
\]

For blocks, ideal confidence is the expected normalized character similarity,
\[
  c^*(s)=\mathbb E[Y^{\mathrm b}\mid S=s].
\]

\CarpDefinition{Calibration} A confidence
function is calibrated if, for almost every confidence value $p$ under the distribution of $C$,
\[
  \mathbb E[Y\mid C=p]=p.
\]

That is, among outputs assigned confidence $p$, the expected correctness is $p$. A calibrated
confidence function need not use all the evidence available to the parser.

\section{Evaluation methodology}\label{sec:4}

For document $d$, let $U_d$ be the collection of returned records and $V_d$ a copy without their
confidence scores (Figure~\ref{fig:workflow}). In Algorithm~\ref{alg:eval}, \textsc{MatchAndScore}
(Algorithm~\ref{alg:match}, Appendix~\ref{app:D}) assigns outcomes $Y_d=(Y_u)_{u\in U_d}$ using $V_d$ and
the ground truth. We apply the same rules to all parsers at each level and evaluate alternatives in
Appendix~\ref{app:F}.

\CarpDiagram
\CarpAlgorithm

\subsection{Word matching and correctness}\label{sec:4.1}

We normalize the parser output and the ground-truth text before matching. For each
annotated region, we use character edit distance to find the closest passage in the parser
output. When available, the parser's block boundaries help us keep columns separate.

We then align the tokens in each passage. If a parser returns a number and its percent
sign separately, we can match them together when the surrounding text supports that
reading. Each word receives one outcome, even if normalization splits it into several tokens.

For the five prompted models, we include only nonempty entries without whitespace in the
returned-word count $M$ and in word metrics. If a model returns a phrase as a single
entry, we can still use it to align the text with the ground truth.

For each in-scope word $u$ containing at least one normalized token, we apply
Definition~\ref{def:1}(a) to its token-level alignment as follows.
\[
  Y_u^{\mathrm{w}}=\begin{cases}
1 & \text{if every token receives credit under the alignment rule,}\\
    0 & \text{if any token has a confirmed error,}\\
    \bot & \text{otherwise.}
  \end{cases}
\]

An insertion occurs when a parser returns an extra word that does not appear in the
corresponding ground-truth passage. For example, if the ground truth reads \textit{Net 30 days}
and the parser returns \textit{Net 30 business days}, we assign \textit{business} a correctness
score of zero. Including insertions allows us to evaluate whether parsers assign high
confidence to words absent from the original document.

We leave a word unscored if it falls in an excluded area, if we cannot tell whether
it belongs to the passage, or if normalization leaves no tokens.

We track unmatched ground-truth words separately. The parser may have omitted a word
or the alignment may have missed it. In either case, we have no confidence score for that
word (Appendix~\ref{app:D}).

\subsection{Block matching and correctness}\label{sec:4.2}

We first look for a predicted box and a ground-truth box that are each other's best match
and have an intersection over union (IoU) of at least 0.50. We check for competing boxes.
Below this threshold, word positions, form labels or the positions of printed characters can
still establish a one-to-one match (Appendix~\ref{app:D.3}).

A parser may split a paragraph into lines or combine adjacent paragraphs. We use reading
order, nearby boxes and available word or line positions to match these groups. If several
matches remain plausible, we leave the blocks unscored.

For a matched span with nonempty ground-truth text $g_u$, we compare the normalized
transcriptions using the character-level Levenshtein distance $\operatorname{Lev}$.
\[
  Y_u^{\mathrm{b}} = 1 - \frac{\operatorname{Lev}(x_u,g_u)}{\max\{\,|x_u|,\,|g_u|\,\}}.
\]
Each edit costs one. If a region has several accepted readings, we score the prediction
against each complete reading and take the highest similarity. An empty prediction scores
zero when the ground truth contains text. We assign no text score if the ground truth is empty.

When several predictions match one region, we score their combined text once. Each block
receives that score and retains its own confidence.

\subsection{Eligibility, coverage, and pooling}\label{sec:4.3}

\CarpDefinition{Eligible observations} For each returned word or block $u$, define two
binary indicators. The confidence indicator $A_u$ is 1 exactly when the parser reports a finite
score $C_u\in[0,1]$. The outcome indicator $K_u$ is 1 exactly when the benchmark can determine the
correctness outcome $Y_u$ from the ground truth. The output is eligible when both conditions hold
($A_uK_u=1$).

We calculate coverage separately for each parser at the word and block levels. Each sum below runs
over all $M$ returned outputs at the chosen level, of which $N$ are eligible.
\[
  \begin{aligned}
    \text{Confidence coverage}             &= \textstyle \frac{1}{M}\sum_u A_u,\\
    \text{Fraction with known correctness} &= \textstyle \frac{1}{M}\sum_u K_u,\\
    \text{Scored coverage}                &= \textstyle \frac{1}{M}\sum_u A_uK_u=\frac{N}{M}.
  \end{aligned}
\]

We pool eligible outputs across documents, giving each weight $1/N$. The probabilities in
Section~\ref{sec:4.4} refer to this population $Q$. Even on the same document collection $\mathcal D$,
parsers can return different sets of eligible outputs. Appendix~\ref{app:A} also reports document-level
averages. Appendix~\ref{app:C.1} gives the formal weighting rule.

We report word agreement as the fraction of scored words that match the ground truth after
normalization and alignment. Similarly, we report mean block similarity as the average
normalized character similarity across scored blocks.

\subsection{Primary confidence metrics}\label{sec:4.4}

\textbf{Calibration.} We adapt binned expected calibration error (ECE)~\citep{r3} to compare
mean confidence with mean word agreement or mean block similarity among outputs with similar
scores. Even under perfect calibration, mean squared error (MSE) can be positive because these
outputs can differ in correctness (Appendix~\ref{app:C.2}). Appendix~\ref{app:A} reports MSE,
which for words is the single-event Brier score~\citep{r1,r2}.

We partition $[0,1]$ into $B$ bins and let $J$ denote the index of the bin containing $C$.
For each nonempty bin $b$, let $n_b$ be its size, $\bar c_b$ its mean confidence, and $\bar y_b$
its mean correctness. Empirical ECE averages the absolute gaps between these means, weighted
by bin size. We multiply the estimate by 100 to report ECE in percentage points.
\[
  \widehat{\mathrm{ECE}}_J=\sum_{b:\,n_b>0}\frac{n_b}{N}\,\left|\bar c_b-\bar y_b\right|.
\]

Binning can mask calibration errors when overconfidence and underconfidence within the same bin
cancel each other out~\citep{r4,r5}. Appendix~\ref{app:C.4} formalizes this limitation.

\textbf{Error discrimination.} Good calibration alone does not guarantee that errors receive lower scores
than successful outputs (Appendix~\ref{app:C.3}). For AUROC and both measures of high-confidence errors, an error ($E=1$) is an incorrect word or a block with similarity below $\tau$. All other
scored outputs count as successes ($E=0$).

We pair each success with every error, including those in other documents. Let $C^+$ and $C^-$
be independent draws from the confidence distributions of successes and errors, respectively. The area under the receiver operating characteristic curve (AUROC) is the fraction
of pairs in which the successful output receives higher confidence, with half credit for ties~\citep{r6}.
\[
  \mathrm{AUROC}=\mathbb P(C^+>C^-)+\tfrac12\,\mathbb P(C^+=C^-).
\]

AUROC is undefined if either outcome is absent. We use AUROC because uninformative confidence
scores yield an expected AUROC of 0.5 regardless of the parser's error rate. By contrast, the
baseline for error average precision (AP)~\citep{r7} depends on the prevalence of errors.
Appendix~\ref{app:A} reports error AP alongside error prevalence.

\textbf{High-confidence errors.} In document processing workflows, confidence scores can help
determine which outputs require manual review and which can be accepted automatically.
A lower confidence cutoff can reduce the review workload but leave more errors undetected.

We consider a policy that would automatically accept outputs with confidence at or above $t$
and send the rest for manual review. For blocks, the similarity threshold $\tau$ determines whether
an output is correct, while the confidence cutoff $t$ determines whether it is retained for use.
For each of the $N$ scored outputs, let $E_u$ indicate an error and $I_u(t)$ indicate retention.
\[
  I_u(t)=\ind\{C_u\ge t\}.
\]
The retained fraction is the share of scored outputs that would bypass review. The retained error
rate is the fraction of retained outputs that are wrong. The share of errors missed is the fraction
of all observed errors that would go unflagged.
\[
\begin{alignedat}{3}
  &\text{Retained fraction} &&\quad q(t)=\mathbb P(C\ge t),
    &&\qquad \widehat q(t)=\frac{1}{N}\sum_u I_u(t),\\[1pt]
  &\text{Retained error rate} &&\quad R(t)=\mathbb P(E=1\mid C\ge t),
    &&\qquad \widehat R(t)=\frac{\sum_u I_u(t)E_u}{\sum_u I_u(t)},\\[1pt]
  &\text{Share of errors missed} &&\quad R_{\mathrm{miss}}(t)=\mathbb P(C\ge t\mid E=1),
    &&\qquad \widehat R_{\mathrm{miss}}(t)=\frac{\sum_u I_u(t)E_u}{\sum_u E_u}.
\end{alignedat}
\]
Rates with a zero denominator are undefined. Tables~\ref{tab:4} and~\ref{tab:5} use the cutoff in Section~\ref{sec:6}. Tables~\ref{tab:A6} and~\ref{tab:A10}
report document-level retention and retained error rates at additional cutoffs.

\subsection{Uncertainty estimates}\label{sec:4.5}

We report 95\% percentile intervals from 1,000 document-level bootstrap samples. For each sample, we
draw documents with replacement from the evaluated subset and recompute the metric, keeping all
outputs from each sampled document together. The intervals show how the estimate varies with the mix
of documents when the saved outputs, annotations, and matching rules are held fixed.
Appendix~\ref{app:B.3} gives the full procedure.

\section{Dataset}\label{sec:5}

\subsection{Document selection}\label{sec:5.1}

CaRP contains 300 PDFs spanning 644 pages from 24 sources~\citep{r15}. The collection includes
government records, scientific publications, technical guides, historical print and handwriting.

After assembling the collection, we used a seeded random draw to assign 50 documents to the
control cohort. We call the remaining 250 documents the challenge cohort (Table~\ref{tab:1}).
Both cohorts come from the same curated collection. We used neither parsing results nor
confidence scores to assign documents, so the challenge label carries no presumption of greater
difficulty. Appendix~\ref{app:B.1} describes the selection and the draw.

\CarpTableOne

\subsection{Ground-truth annotations}\label{sec:5.2}

Reviewers compared the annotations for all 300 PDFs with the original pages. They corrected
transcription errors and adjusted region boundaries where needed (Appendix~\ref{app:B.2}).
When a passage had more than one valid reading, reviewers recorded each in full. We accept
the same readings for every system.

The final dataset contains 12,650 annotated regions. Each annotation gives the region's type,
its coordinates on the page and, where applicable, a transcription. We use this transcription
to align words because we have verified coordinates only for regions (Section~\ref{sec:4.1}).

\FloatBarrier

\section{Experimental setup}\label{sec:6}

We ran all seven systems on the same 300 PDFs. Table~\ref{tab:2} shows which confidence
scores each system supplied. For the five models asked to estimate both scores, we used
the same prompt, image settings and output limit of 128,000 tokens per page~\citep{results}.

Kimi and Nemotron each reached the token limit on one page, in different documents.
We excluded both documents from every comparison so that all systems were evaluated
on the same 298 PDFs (638 pages). These comprise 248 challenge documents and 50 controls.
Appendix~\ref{app:E} reports settings, costs and completion counts.

\CarpTableTwo

For words, the prompt specified that an exact match includes case and punctuation.
For blocks, it asked for the expected normalized character similarity to the ground truth,
ignoring markup. We scored every system under the same rules,
preserving case and normalizing some punctuation differences. Appendix~\ref{app:C.5}
bounds the effect of word-label errors on calibration.

We used $B=10$ equal-width bins for ECE. Each bin includes its lower endpoint and excludes
its upper endpoint, except that the last bin includes 1. We set the block success threshold
to $\tau=0.95$ and the retention cutoff to $t=0.95$ for both words and blocks.
Figures~\ref{fig:2} and~\ref{fig:3} vary $\tau$ and $t$, respectively.
Table~\ref{tab:A12} compares binning schemes.

\FloatBarrier

\section{Results}\label{sec:7}

\subsection{Word confidence}\label{sec:7.1}

We evaluated confidence for 1,393,037 of the 1,437,427 words returned. GPT and Kimi
had the lowest pooled word ECE (0.60 and 0.72 percentage points). Pulse Ultra OCR and
Claude had the highest observed AUROCs (0.909 and 0.902), compared with
0.769 for GPT and 0.714 for Kimi (Table~\ref{tab:3}).
Appendix~\ref{app:F.1} examines how the word scoring rule affects these metrics for three systems.

\CarpTableThree

\Needspace{15\baselineskip}
At $t=0.95$, GPT flagged 0.43\% of scored words and Pulse Ultra OCR flagged 24.45\%.
Counting all returned words, including those with unknown outcomes, raises these shares
to 0.98\% and 26.60\% (Table~\ref{tab:6}). Among scored words that bypassed review, the error
rate was 0.97\% for GPT and 0.47\% for Pulse Ultra OCR (Table~\ref{tab:4}).

\CarpTableFour

All six systems had higher word agreement on challenge documents than on controls
(Table~\ref{tab:A2}). The split used no measure of difficulty. Pulse Ultra OCR had similar word ECE on
challenge documents and controls (1.85 and 1.84 percentage points). All five prompted models
had lower ECE on challenge documents (Figure~\ref{fig:1}).

\CarpFigureOne

\FloatBarrier
\Needspace{17\baselineskip}
\subsection{Block confidence}\label{sec:7.2}

\CarpTableFive

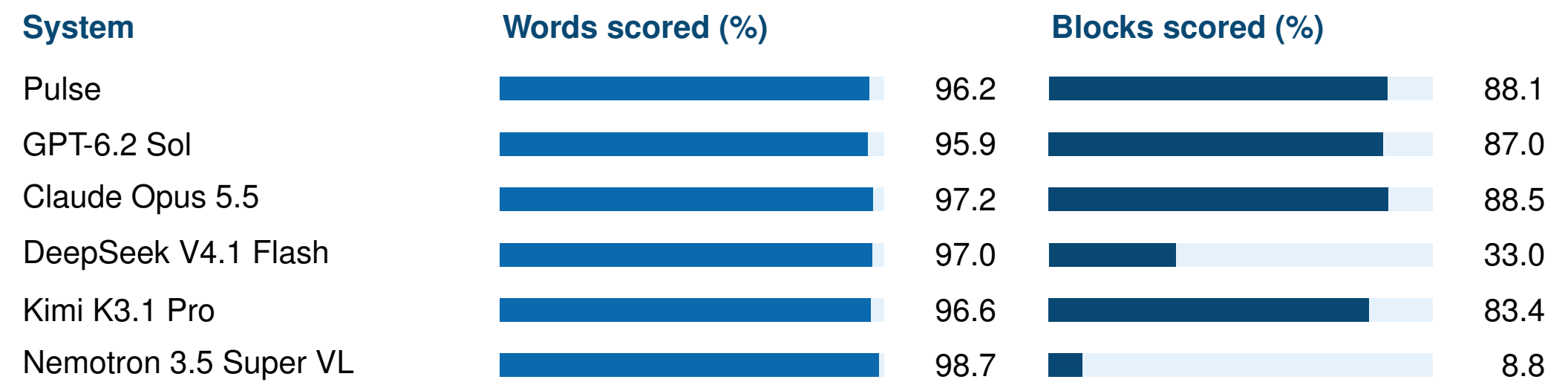
\begin{figure}[!htbp]
\centering
\begin{tikzpicture}[x=.973pt,y=1pt,font=\sffamily\footnotesize]
\node[anchor=west,text=PulseNavy] at (0,15) {\textbf{System}};
\node[anchor=west,text=PulseNavy] at (125,15) {\textbf{Words scored (\%)}};
\node[anchor=west,text=PulseNavy] at (268,15) {\textbf{Blocks scored (\%)}};
\node[anchor=west] at (0,0) {Pulse};
\fill[PulseTint] (128,-3) rectangle ++(100,6); \fill[PulseBlue] (128,-3) rectangle ++(96.157,6); \node[anchor=east] at (261,0) {96.2};
\fill[PulseTint] (271,-3) rectangle ++(100,6); \fill[PulseNavy] (271,-3) rectangle ++(88.123,6); \node[anchor=east] at (404,0) {88.1};
\node[anchor=west] at (0,-14) {GPT-6.2 Sol};
\fill[PulseTint] (128,-17) rectangle ++(100,6); \fill[PulseBlue] (128,-17) rectangle ++(95.898,6); \node[anchor=east] at (261,-14) {95.9};
\fill[PulseTint] (271,-17) rectangle ++(100,6); \fill[PulseNavy] (271,-17) rectangle ++(87.040,6); \node[anchor=east] at (404,-14) {87.0};
\node[anchor=west] at (0,-28) {Claude Opus 5.5};
\fill[PulseTint] (128,-31) rectangle ++(100,6); \fill[PulseBlue] (128,-31) rectangle ++(97.223,6); \node[anchor=east] at (261,-28) {97.2};
\fill[PulseTint] (271,-31) rectangle ++(100,6); \fill[PulseNavy] (271,-31) rectangle ++(88.488,6); \node[anchor=east] at (404,-28) {88.5};
\node[anchor=west] at (0,-42) {DeepSeek V4.1 Flash};
\fill[PulseTint] (128,-45) rectangle ++(100,6); \fill[PulseBlue] (128,-45) rectangle ++(96.967,6); \node[anchor=east] at (261,-42) {97.0};
\fill[PulseTint] (271,-45) rectangle ++(100,6); \fill[PulseNavy] (271,-45) rectangle ++(33.041,6); \node[anchor=east] at (404,-42) {33.0};
\node[anchor=west] at (0,-56) {Kimi K3.1 Pro};
\fill[PulseTint] (128,-59) rectangle ++(100,6); \fill[PulseBlue] (128,-59) rectangle ++(96.594,6); \node[anchor=east] at (261,-56) {96.6};
\fill[PulseTint] (271,-59) rectangle ++(100,6); \fill[PulseNavy] (271,-59) rectangle ++(83.430,6); \node[anchor=east] at (404,-56) {83.4};
\node[anchor=west] at (0,-70) {Nemotron 3.5 Super VL};
\fill[PulseTint] (128,-73) rectangle ++(100,6); \fill[PulseBlue] (128,-73) rectangle ++(98.678,6); \node[anchor=east] at (261,-70) {98.7};
\fill[PulseTint] (271,-73) rectangle ++(100,6); \fill[PulseNavy] (271,-73) rectangle ++(8.777,6); \node[anchor=east] at (404,-70) {8.8};
\end{tikzpicture}
\caption{Scored coverage on the shared PDFs. Each bar shows the percentage of all returned
units with both a confidence score and a usable ground-truth label. The Pulse row combines
Ultra OCR for words and Ultra 3 for blocks.}\label{fig:E1}
\end{figure}

We scored 42,553 of 63,119 returned blocks (Figure~\ref{fig:E1}). Coverage was 88.49\% for Claude,
8.78\% for Nemotron and 33.04\% for DeepSeek. For Nemotron and DeepSeek, a box and
its text sometimes pointed to different regions on the page. Their block scores can reflect
both localization and transcription errors (Appendix~\ref{app:B.2}).

Pooled block AUROC was 0.843 for Pulse Ultra 3, 0.803 for GPT and 0.791 for Claude.
Only 146 ground-truth regions had a one-to-one match from all six systems. These regions
contained too few errors for a direct comparison of AUROCs (Appendix~\ref{app:A.5}).

Raising the similarity threshold from $\tau=0.95$ to exact agreement lowered pass rates
from 23.18--98.23\% to 12.80--90.55\% across systems (Figure~\ref{fig:2}). With matches
fixed, GPT's AUROC fell from 0.803 to 0.665.

The scoring rule also matters. On the same 8,257 Claude blocks with confidence of at least
0.95, the error rate was 0.70\% under our default rule, 0.81\% under ParseBench-2 and
2.58\% under OmniDocBench (Appendix~\ref{app:F.2}). Figure~\ref{fig:F2} compares calibration
across rules.

\CarpFigureTwo

\subsection{Effect of the confidence cutoff}\label{sec:7.3}

Raising Claude's confidence cutoff from 0.95 to 0.99 increased the share of scored words
sent for review from 16.76\% to 88.88\%. The share of word errors missed fell from 16.50\%
to 0.75\%, and the error rate among the remaining words fell from 0.25\% to 0.09\%
(Figure~\ref{fig:3}). At the higher cutoff, Claude retained just 480 of 10,438 scored blocks.
Only one of those 480 fell below the similarity threshold.

In an exploratory comparison, we flagged the lowest-confidence 5\% of all words each system
returned (Table~\ref{tab:6}). Pulse Ultra OCR missed an estimated 3.14 percentage points more
of the observed errors than Claude (paired 95\% interval, $-4.28$ to $10.15$).

\begin{table}[!htbp]
  \CarpTableStyle\CarpDataRows
  \caption{Word review volume and observed errors missed under two review policies}\label{tab:6}
  \begin{tabular}{Q{.193}U{.135}U{.139}U{.118}U{.132}U{.131}U{.152}}
    \CarpTop
    & \multicolumn{4}{c}{\CarpHead{Confidence below 0.95}} & \multicolumn{2}{c}{\CarpHead{5\% review budget}} \\
    \cmidrule(lr){2-5}\cmidrule(lr){6-7}\rowcolor{PulseTint}
    \CarpHead{System} & \CarpHead{Words} & \CarpHead{\% of all} & \CarpHead{PDFs} & \CarpHead{Missed (\%)} & \CarpHead{Missed (\%)} & \CarpHead{95\% CI} \\
    \CarpMid
    Pulse Ultra OCR & 64,832 & 26.60 & 298 & 13.75 & 48.41 & \CarpInterval{44.00}{53.78} \\
    GPT-6.2 Sol & 2,413 & 0.98 & 127 & 86.22 & 60.72 & \CarpInterval{51.59}{68.78} \\
    Claude Opus 5.5 & 43,257 & 18.16 & 285 & 16.50 & 45.27 & \CarpInterval{37.76}{53.22} \\
    Kimi K3.1 Pro & 9,806 & 4.19 & 170 & 71.80 & 68.42 & \CarpInterval{61.53}{74.48} \\
    DeepSeek V4.1 & 8,551 & 3.61 & 181 & 80.38 & 77.14 & \CarpInterval{71.99}{82.27} \\
    Nemotron 3.5 & 31,916 & 13.39 & 182 & 59.61 & 80.42 & \CarpInterval{75.84}{84.50} \\
    \CarpBottom
  \end{tabular}
  \CarpNote{Words and PDFs count flagged words and documents with at least one flag. Both policies count all returned words toward review volume. Missed (\%) is the share of observed errors left unflagged (Appendix~\ref{app:B.3}).}
\end{table}

\CarpFigureThree

\FloatBarrier

\section{Limitations}\label{sec:8}

\textbf{Ground truth and matching.} Reviewers may miss transcription errors, misplaced
boundaries or valid alternative readings.

Repeated text, overlapping regions and inaccurate predicted boxes can lead us to match a
block to the wrong region or leave it unscored. The blocks we score may therefore be
unrepresentative of all returned blocks. The bootstrap intervals do not account for
uncertainty in the annotations or the matches.

\textbf{Scoring and error severity.} Normalization can hide meaningful differences. When
several blocks share a score, a mistake in one line can lower the score of another. Our primary
block score gives every character edit the same cost. Changing a digit
in a monetary amount incurs the same penalty as a one-letter typo. In a long block, even a change to
the amount can leave similarity above $\tau=0.95$ (Appendix~\ref{app:D.4}). Appendix~\ref{app:F}
evaluates the same matched blocks using a severity-aware text score adapted from ParseBench-2.

\textbf{Provider selection.} We evaluated a system only if the provider's terms of service
did not restrict this benchmark or the provider gave us explicit permission to conduct it.

\textbf{Comparisons across systems.} Pulse developed CaRP and is one of the providers
evaluated. Even on the same documents, systems may return different words, draw different
block boundaries or report confidence for different outputs. Restricting the comparison to
regions that all six systems match favors text that is easy to locate
(Appendix~\ref{app:A.5}). Results may also depend on normalization, matching thresholds
and input resolution.

\textbf{Generalization.} Both cohorts come from a curated collection of short documents.
The mix of languages, layouts and handwriting may differ from that in a deployment.
The reported error rates apply to the documents and settings evaluated here.

\section{Conclusion}\label{sec:9}

CaRP evaluates whether confidence scores help reviewers find mistakes in parsed documents.
How reliable these scores appear depends in part on how correctness is measured. On the same
8,257 high-confidence blocks from one system, error rates ranged from 0.70\% to 2.58\% across
three scoring rules with a passing threshold of 0.95.

With the scoring rule held fixed, calibration and error detection favored different systems.
The two systems with the lowest word calibration error ranked third and fourth by AUROC
for detecting word errors.

The two systems with the highest word AUROCs illustrate why the review budget matters.
At a cutoff of 0.95, Pulse Ultra OCR flagged 26.60\% of returned words and missed 13.75\% of
observed word errors. Claude flagged 18.16\% and missed 16.50\%. When we limited review to
the lowest-confidence 5\% of returned words, Pulse Ultra OCR missed an estimated 48.41\% of
observed errors and Claude missed 45.27\%.

A useful comparison therefore starts with a definition of correctness suited to the task and
a common review budget. CaRP reports which outputs could be scored and what share of
the observed errors would escape review under that policy.

\FloatBarrier
`\begingroup
\small
\setlength{\bibsep}{0.5pt plus 0.5pt minus 0.5pt}

\endgroup

\clearpage
\appendix
\phantomsection
\pdfbookmark[1]{Appendix contents}{carp.appendix.contents}
\section*{Appendix contents}
\begingroup
\makeatletter
\newcommand{\AppSection}[1]{%
  \l@section{\numberline{\ref*{app:#1}}\hyperref[app:#1]{\nameref*{app:#1}}}{\pageref{app:#1}}}
\newcommand{\AppSubsection}[1]{%
  \l@subsection{\numberline{\ref*{app:#1}}\hyperref[app:#1]{\nameref*{app:#1}}}{\pageref{app:#1}}}
\makeatother
\AppSection{A}
\AppSubsection{A.1}
\AppSubsection{A.2}
\AppSubsection{A.3}
\AppSubsection{A.4}
\AppSubsection{A.5}
\AppSection{B}
\AppSubsection{B.1}
\AppSubsection{B.2}
\AppSubsection{B.3}
\AppSection{C}
\AppSubsection{C.1}
\AppSubsection{C.2}
\AppSubsection{C.3}
\AppSubsection{C.4}
\AppSubsection{C.5}
\AppSection{D}
\AppSubsection{D.1}
\AppSubsection{D.2}
\AppSubsection{D.3}
\AppSubsection{D.4}
\AppSection{E}
\AppSubsection{E.1}
\AppSubsection{E.2}
\AppSubsection{E.3}
\AppSubsection{E.4}
\AppSection{F}
\AppSubsection{F.1}
\AppSubsection{F.2}
\AppSubsection{F.3}
\endgroup
\clearpage

\CarpAppendix{Supplementary confidence results}
\subsection{Pooled metrics and cohort comparisons}\label{app:A.1}

\begingroup
\setlength{\intextsep}{6pt plus 1pt minus 1pt}
\setlength{\textfloatsep}{7pt plus 1pt minus 1pt}
\setlength{\floatsep}{8pt plus 1pt minus 1pt}
Table~\ref{tab:A1} gives intervals for the pooled estimates in Tables~\ref{tab:3}--\ref{tab:5}.
We recomputed each metric on 1,000 bootstrap samples of 298 documents drawn with
replacement (Appendix~\ref{app:B.3}). Pooled AUROC includes pairs from different documents.
Tables~\ref{tab:A5} and~\ref{tab:A9} average within-document AUROCs.

\CarpTableAOne
\CarpTableATwo
\FloatBarrier
\textbf{Error average precision.} We sort scored outputs by increasing confidence and group ties.
Let $e_j$ count new errors in group $j$, $H_j$ cumulative errors and $L_j$ cumulative outputs.
For $n_->0$ total errors, $\widehat{\mathrm{AP}}=\sum_j(e_j/n_-)(H_j/L_j)$.
If all scores tie, AP equals error prevalence, the fraction of scored outputs that are errors.
The expected AP of a random ranking also depends on prevalence~\citep{r7}.

\textbf{Mean squared error.} Table~\ref{tab:A3} reports
$\mathrm{MSE}=N^{-1}\sum_{u=1}^N(C_u-Y_u)^2$ for word agreement and continuous block
similarity. For words, MSE is the single-event Brier score~\citep{r1,r2}.

\CarpTableAThree
\FloatBarrier
\endgroup

\begingroup
\setlength{\intextsep}{7pt plus 2pt minus 1pt}
\setlength{\textfloatsep}{8pt plus 2pt minus 1pt}
\setlength{\floatsep}{9pt plus 2pt minus 1pt}
\subsection{Word metrics by document}\label{app:A.2}
In Tables~\ref{tab:A4}--\ref{tab:A11}, we compute each metric within a document, then average
over the $n$ documents where it is defined. Brackets give 95\% document-bootstrap intervals
(Appendix~\ref{app:B.3}). GPT had the lowest word ECE both when pooling
words (0.60 percentage points) and when averaging over documents (1.88 points). Computing
ECE separately prevents gaps in different documents from canceling (Appendix~\ref{app:C.1}).

\CarpTableAFour
\clearpage
\CarpTableAFive
\CarpTableASix
\CarpTableASeven
\FloatBarrier
{\small AUROC requires both successes and errors. AP requires at least one error. The prevalence
in Table~\ref{tab:A5} uses the documents eligible for AP. A document with scored words but none
at or above the cutoff contributes zero to retention and no value to the retained error rate.\par}
\clearpage

\subsection{Block metrics by document}\label{app:A.3}
Tables~\ref{tab:A8}--\ref{tab:A11} use the same averaging procedure as Appendix~\ref{app:A.2}.
ECE and MSE use continuous similarity. A block with similarity below $\tau=0.95$ counts as an
error. Prevalence in Table~\ref{tab:A9} uses only documents with errors. At $t=0.99$, Claude
retained 480 blocks from 83 documents. Only these documents contribute to its mean retained
error rate (Table~\ref{tab:A10}).

\CarpTableAEight
\CarpTableANine
\clearpage
\CarpTableATen
\CarpTableAEleven
\FloatBarrier
\endgroup
\clearpage

\subsection{Sensitivity to confidence binning}\label{app:A.4}
Adaptive bins raised Pulse Ultra 3's block ECE from 0.11 to 0.26 percentage points
(Table~\ref{tab:A12}). Of 10,566 scored Pulse Ultra 3 blocks, 10,474 fell in the highest
equal-width bin, where mean confidence was 99.33\% and mean similarity was 99.36\%.

\CarpTableATwelve
\FloatBarrier
We compared ten equal-width bins with up to twenty approximately equal-count bins on the same
outputs~\citep{r19}. Only nonempty bins contribute to ECE. For $j=1,\ldots,19$, we placed a boundary between distinct scores at the
cumulative count nearest $jN/20$, taking the lower count in a tie. We merged duplicate boundaries
and recomputed them in each bootstrap sample. Tied scores always stay together.

\subsection{Block confidence on shared ground-truth regions}\label{app:A.5}
We used each region's document, page and index to find one-to-one matches shared by
all six systems that report block confidence. Excluding splits and merges left 146 regions
on 111 pages across 88 documents. Each parser kept its own text and block boundaries.

\CarpTableAThirteen
\FloatBarrier
GPT and Kimi had no failures on these regions. Pulse Ultra 3 and Claude each had one,
DeepSeek had seven and Nemotron had 119. In 3 of the 7 DeepSeek failures and 79 of the
119 Nemotron failures, the text and box pointed to different regions (Appendix~\ref{app:B.2}).
With only one failure, every pair used to compute AUROC includes that same block. We treat these estimates
as descriptive. All systems used the same bootstrap samples, including documents without
shared regions (Appendix~\ref{app:B.3}).

\clearpage
\CarpAppendix{Dataset construction and uncertainty}
\subsection{Document selection and cohort assignment}\label{app:B.1}

\textbf{Collection.} We first drew candidates by source, keeping one PDF per identified document
family. Of 197 printed candidates, we selected 114 by limiting repeated layouts and favoring
underrepresented document subtypes and languages. We also kept 30 documents with handwriting
after reviewing legibility. These account for 32 pages.

We then screened 332 additional candidates and chose 156 for layout variety, source diversity
and text volume. We limited repeated templates and capped each source's contribution to the
additions at 24,000 estimated tokens, using the larger of the PDF text and OCR estimates on
each page. We included standalone supplements and archival images packaged as PDFs.
Tables~\ref{tab:B1} and~\ref{tab:B2} give the length and source distributions.

\CarpTableBOne
\CarpTableBTwo
\FloatBarrier

\textbf{Cohort assignment.} We appended each document's \texttt{example\_id} to the fixed prefix
\nolinkurl{confidence-cleared-932-selection-20261216:control:} and sorted the resulting
UTF-8 strings by ascending SHA-256 digest. The first 50 distinct families formed the control
cohort. All 300 documents have distinct family identifiers, so this selected the first 50 PDFs.
An earlier release selected challenge documents using parser errors. In this release the
challenge cohort is the complement of the control sample.

\textbf{Language.} Our selection records assign 204 documents to English and 81 to 19 other
languages. The remaining 15 have no determinate language tag. A single tag may miss
other languages in the same document.

\textbf{Overlap checks.} All 300 PDF hashes and 644 rendered page hashes were distinct. We
found no exact PDF or page-image matches in the available Pulse training inventory.
These checks can miss different versions of the same material.

\clearpage
\subsection{Annotations and page coordinates}\label{app:B.2}

\textbf{Existing annotations.} The initial 144 PDFs covered 304 pages. We used existing
region annotations for 303 pages and converted the GNHK transcription~\citep{gnhk} of one
handwritten page into 18 regions.

\textbf{New annotations.} A primary model transcribed the 340 additional pages by region.
On 324 pages, two models from different families independently checked the transcription
against the image, and the primary model adjudicated disagreements. On the other 16 pages,
we identified the layout and transcribed individual crops in separate steps.

Of 169 pages flagged for revision, seven required manual review. An automated correction pass
revised 68 of the remaining 162 pages, left 92 unchanged and failed on two. We kept the
earlier annotations when correction failed.

\textbf{Human verification.} Reviewers checked all 644 pages of 300 PDFs in an interface that displayed
each page alongside its annotations and the parser outputs. They could edit transcriptions,
combine regions and record alternative readings. We finalized the 12,650 regions before
rescoring the saved outputs. No region remained marked as uncertain.

\textbf{Page coordinates.} We verified the ground-truth coordinates on all 644 pages. We
interpreted each prompted model's boxes as pixels in the supplied image, as requested in
the prompt. A box can fall within the page and still point to the wrong region. We retained
the original matches and scores. Words could also be aligned by text alone.

\textbf{Alignment check.} For scored one-to-one matches, we checked whether the predicted
text occurred exactly once among predicted blocks and once among ground-truth regions on
that page. We stripped tags, applied Unicode NFKC and case folding, kept only letters and
digits, and required at least 18 such characters. The text identified a different region from
the spatial match for 186 of 232 eligible Nemotron blocks, 91 of 2,191 DeepSeek blocks and
2 of 5,493 Kimi blocks. We found no conflicts among 5,927 eligible GPT blocks or 6,864
Claude blocks. This selected subset cannot establish the overall mismatch rate.

\subsection{Document bootstrap and confidence intervals}\label{app:B.3}

For each of 1,000 replicates, we drew $K$ documents uniformly with replacement from the
analysis set, including documents without eligible outputs. We used $K=298$ for the paired
comparison, 248 for the challenge cohort and 50 for controls. Draws from the full comparison
let the cohort proportions vary. We sorted document identifiers and used Python's
\texttt{random.Random} (seed \texttt{20261119}) to make $K$ calls to \texttt{randrange($K$)} per
replicate. We shared the draws across systems and metrics within each set.
Appendix~\ref{app:F.3} gives the separate seed for comparisons across correctness rules.

For pooled estimates, we repeated each document's outputs according to its draw count
and recomputed the metric. For document averages, we weighted each defined document
value by its draw count and divided by the sum of those counts.

We report the 2.5th and 97.5th percentiles of defined replicates. An interval requires a defined
point estimate, at least two contributing documents and at least 20 defined replicates. For
paired differences, both sides must meet the document minimum, and each replicate must
have both estimates to contribute.

\textbf{Fixed review budget.} ConfBench~\citep{r23} measures the gain in error detection over random
review at a fixed budget. We report the share of observed errors missed. For Table~\ref{tab:6}, we
pooled each system's returned words, including those with unknown outcomes. We ranked
them by increasing confidence. We rounded the 5\% budget down to a whole number of words
and included just enough of the boundary tie to fill it. We counted the same fraction of
the tied errors as flagged, giving the expectation under random tie breaking. We recomputed the cutoff
and tie fraction in each paired replicate. The intervals are exploratory and unadjusted for
multiple comparisons. Equal shares can entail different word counts and review times.

Resampling documents preserves dependence within pages and across pages of the same
document. Shared templates can still create dependence between documents. The intervals
measure variation in the document mix with fixed predictions, annotations and matches.

\clearpage
\CarpAppendix{Mathematical properties of confidence}

\subsection{The population of eligible outputs}\label{app:C.1}
Fix the parser, document distribution, output level, and matching and scoring rules.
For each document $d$, let $\mathcal S_d$ be the set of eligible outputs in Algorithm~\ref{alg:eval}
and $N_d$ its size.
\[
  \mathcal S_d=\{u\in U_d:A_uK_u=1\},\qquad N_d=|\mathcal S_d|.
\]
Draw a document $D$ and write $\mathbb E_{\mathrm{doc}}$ for expectation over this draw and
any randomness in inference. If $0<\mathbb E_{\mathrm{doc}}[N_D]<\infty$, the pooled distribution $Q$ satisfies
\begin{equation*}
  \mathbb E_Q[h]=
  \frac{\mathbb E_{\mathrm{doc}}\!\left[\sum_{u\in\mathcal S_D}h_u\right]}
       {\mathbb E_{\mathrm{doc}}[N_D]}
  \tag{C.1}\label{eq:C.1}
\end{equation*}
for any bounded measurable function $h$ of an output and its document. For a uniform draw from the
observed documents with fixed outputs, the common factor $1/|\mathcal D|$ cancels. Each of the $N$ eligible
outputs then has weight $1/N$, even if outputs within a document are dependent.

\textbf{Pooling and document averages.} Appendix~\ref{app:A.2} instead computes the metric
within each document and averages the defined values. For ECE, averaging within each document also changes which
errors can cancel one another. Suppose two documents each contain one scored word, both with confidence
0.5, and exactly one word is correct. In the pooled bin, mean confidence equals mean agreement,
so ECE is zero. In each document the absolute gap is 0.5, giving a mean ECE of 50 percentage points.

In the rest of this appendix, probabilities and expectations refer to $Q$. We keep this
population fixed when comparing confidence functions. Eligible scores and outcomes lie in $[0,1]$.

\subsection{Ideal confidence and squared error}\label{app:C.2}
For inference evidence $S$, write $c^*(S)=\mathbb E[Y\mid S]$. Every measurable confidence
function $f$ with values in $[0,1]$ satisfies
\begin{equation*}
  \mathbb E[(f(S)-Y)^2]
  =\mathbb E[(f(S)-c^*(S))^2]+\mathbb E[\operatorname{Var}(Y\mid S)].
  \tag{C.2}\label{eq:C.2}
\end{equation*}
To prove this, write $f(S)-Y=(f(S)-c^*(S))+(c^*(S)-Y)$ and square. Conditional on $S$,
the first term is fixed and the second has mean zero. Their cross term therefore vanishes in
expectation. Changing $f$ leaves the variance term fixed. The first term in
\eqref{eq:C.2} vanishes exactly when $f(S)=c^*(S)$ almost surely, proving the minimization
claim in Definition~\ref{def:2}.

\textbf{Calibration of the ideal score.} Since $c^*(S)$ is a function of the evidence, iterated
expectation gives
\[
 \mathbb E[Y\mid c^*(S)]
 =\mathbb E\!\left[\mathbb E[Y\mid S]\mid c^*(S)\right]
 =c^*(S).
\]
A calibrated score can still discard useful evidence. For example, the constant score
$C=\mathbb E[Y]$ is calibrated even when $S$ determines correctness exactly.

\textbf{What MSE measures.} For a reported score $C$, let $m(C)=\mathbb E[Y\mid C]$.
Applying the same expansion conditional on $C$ and using total variance gives
\[
\begin{aligned}
 \mathbb E[(C-Y)^2]
 &=\mathbb E[(C-m(C))^2]+\mathbb E[\operatorname{Var}(Y\mid C)]\\
 &=\mathbb E[(C-m(C))^2]+\operatorname{Var}(Y)-\operatorname{Var}(m(C)).
\end{aligned}
\]
Calibration makes the first term zero. MSE can remain positive because outputs with the
same confidence can differ in correctness. The last term measures how much the conditional
mean of correctness varies across scores.

\clearpage
\subsection{Calibration, ranking and retained errors}\label{app:C.3}
\textbf{Ranking.} For words, let $Y=Y^{\mathrm w}$ and $a=\mathbb P(Y=1)\in(0,1)$. A constant score $C=a$
is calibrated, yet every success--error pair ties and AUROC is $1/2$. Conversely, suppose the
evidence separates the classes perfectly and the parser assigns 0.9 to successes and 0.1 to
errors. AUROC is one, but the corresponding success rates are 1 and 0.

In the population AUROC formula, $C^+$ and $C^-$ are independent draws from the score
distributions conditional on success and error. Holding those distributions fixed, changing
error prevalence leaves AUROC unchanged. A strictly increasing transformation of confidence
also preserves AUROC because it preserves every ordering and tie~\citep{r6}.

\textbf{Retained words.} Let $H=\{C\ge t\}$ and $q(t)=\mathbb P(H)>0$. If $C$ is calibrated
for word agreement, conditioning on $C$ gives
\begin{equation*}
  R(t)=\mathbb E[1-Y^{\mathrm w}\mid H]
      =\mathbb E[1-C\mid H]\le 1-t.
  \tag{C.3}\label{eq:C.3}
\end{equation*}
At $t=0.95$, at most 5\% of retained words are wrong in this calibrated population.

\textbf{Retained blocks.} At a fixed similarity threshold $\tau$, the retained error rate is
$R(t)=\mathbb P(Y^{\mathrm b}<\tau\mid H)$ for $q(t)>0$. Calibration to mean similarity does
not imply $R(t)\le 1-t$. Suppose every block receives confidence 0.95, with $t=\tau=0.95$.
If every similarity is 0.95, all blocks pass. If half have similarity 0.94 and half 0.96,
half fail. Both populations are calibrated and retain every block.

For $\tau<1$, a weaker bound follows from
$(1-\tau)\ind\{Y^{\mathrm b}<\tau\}\le 1-Y^{\mathrm b}$.
Take expectations conditional on $H$ and use mean-similarity calibration to obtain
\[
 \mathbb P(Y^{\mathrm b}<\tau\mid H)
 \le \min\!\left\{1,\frac{\mathbb E[1-C\mid H]}{1-\tau}\right\}
 \le \min\!\left\{1,\frac{1-t}{1-\tau}\right\}.
\]
At $t=\tau=0.95$ the rightmost bound is one, so the cutoff alone gives no useful guarantee.

\subsection{What binning can hide}\label{app:C.4}
For the fixed partition of $[0,1]$ into $B$ bins in Section~\ref{sec:4.4}, let
$J\in\{1,\ldots,B\}$ denote the index of the bin containing $C$. Write $m(C)=\mathbb E[Y\mid C]$.
Since $C$ determines $J$, iterated expectation and conditional Jensen's inequality give
\begin{equation*}
 \mathrm{ECE}_{J}(Y)
 =\mathbb E\bigl|\mathbb E[C-Y\mid J]\bigr|
 =\mathbb E\bigl|\mathbb E[C-m(C)\mid J]\bigr|
 \le \mathbb E|C-m(C)|.
 \tag{C.4}\label{eq:C.4}
\end{equation*}
Overconfidence and underconfidence can cancel within a bin~\citep{r5}. The inequality compares
two population quantities. Sampling variation can put the empirical ECE above the population
calibration error. We express errors here on the unit scale and multiply ECE by 100 for reporting.

\subsection{Sensitivity to word-label errors}\label{app:C.5}
Fix the eligible words, their scores and their bins. Let $Y=Y^{\mathrm w}$ denote benchmark
agreement and $T\in\{0,1\}$ indicate whether the word is correct on the source page under the
same normalization. Set $\delta=\mathbb P(Y\ne T)$. By the reverse triangle inequality and conditional Jensen,
\[
 |\mathrm{ECE}_{J}(Y)-\mathrm{ECE}_{J}(T)|
 \le \mathbb E\bigl|\mathbb E[Y-T\mid J]\bigr|
 \le \mathbb E|Y-T|=\delta.
\]
Conditioning on $C$ gives the same bound for unbinned absolute calibration error. For empirical
ECE, changing $k$ of $N$ labels changes the estimate by at most $100k/N$ percentage points.

For binary labels, $|(C-Y)^2-(C-T)^2|=|Y-T|\,|1-2C|\le|Y-T|$. Thus MSE changes
by at most $\delta$. For the retention event $H=\{C\ge t\}$ with $q(t)>0$, the absolute change
in the retained error rate is at most $\mathbb P(Y\ne T\mid H)\le\min\{1,\delta/q(t)\}$.
We did not measure $\delta$. These bounds require an unchanged set of eligible words.

\clearpage
\CarpAppendix{Matching and correctness rules for words and blocks}

\begingroup
\setlength{\parskip}{3pt}
\CarpScoreAlgorithm

\subsection{Word order and normalization}\label{app:D.1}
We preserve word order within each parent block and use box overlap to place words without
a parent. For tables we separate captions, cell text and surrounding text, counting nested
content once. We apply Unicode NFKC, standardize quotes and dashes, and remove formatting
tags. We preserve case, numeric signs and internal separators. A token boundary can differ from a
parser's word boundary, as with currency symbols or words broken across lines.

\subsection{Span selection and word alignment}\label{app:D.2}
For each region, we search its page and the neighboring pages for matching text. We favor
nonoverlapping passages that cover more text with fewer character edits. If a phrase appears
more than once, reading order and verified positions help identify the right occurrence.

We align tokens within each passage by edit distance. For example, if the ground truth
reads \textit{Net 30 days} and the parser returns \textit{Net 20 days}, only the middle word is
wrong. The three words receive labels $1,0,1$. We can join adjacent pieces when both
the ground truth and the surrounding text support a single reading.

If a region has several accepted readings, we compare token agreement for each one and
repeat the alignment with the selected reading. We never combine words from different
readings of the same passage. We leave uncertain or excluded text unscored.

\subsection{Block matching and ambiguous regions}\label{app:D.3}
We use the page coordinates in Appendix~\ref{app:B.2}. Word positions can show that overlapping
line boxes belong to separate rows. For forms, we also check the position of the label.
When available, PDF character positions help us locate the printed text within a larger box.
Of the 37,468 scored one-to-one matches, 1,578 (4.21\%) had an IoU below 0.50 between
the original boxes. For splits and merges, we check the order and combined
extent of the pieces against nearby regions. We leave ambiguous matches unscored.

We compare visible text in reading order after normalizing markup, spacing and typographic
variants. We score checkbox labels independently of selection state. A check mark alone
receives no text score. If two complete readings tie for the highest similarity, we prefer
the primary reading. We apply the same rules to every parser without using its confidence scores.

\subsection{Block similarity and the success threshold}\label{app:D.4}
Changing \textit{\$1,000} to \textit{\$9,000} in a correct 1,000-character block gives $Y^{\mathrm b}=0.999$.
It passes at $\tau=0.95$ and fails at $\tau=1$. Figure~\ref{fig:2} holds the matches fixed as
$\tau$ varies. Equality counts as success. AUROC requires both classes.
\endgroup

\clearpage
\CarpAppendix{Parsing quality and experimental settings}
\subsection{Parsing scores and cost per page}\label{app:E.1}

Both scores in Table~\ref{tab:E1} weight the 298 shared PDFs equally and use the primary
ground-truth readings. Layout contributes on 108 pages from 58 PDFs. We computed the
adapted ParseBench-2 score for Pulse Ultra 3, GPT and Claude only.

\CarpTableEOne
\FloatBarrier

\textbf{Primary parsing score.} We compare each parsed document with the ground truth across
nine categories~\citep{r13}. We score words, numbers and checkbox marks separately. For each,
we divide the total number of insertions, deletions and substitutions by the larger of the two
token counts and subtract this ratio from one, flooring the score at zero. We score table cell text and
adjacency using T-LAG, introduced by Pandey et al.~\citep{r25} in PulseBench-Tab.
Layout measures bounding-box overlap (intersection
over union), and structure measures agreement on block types and heading hierarchy. We score
formulas by the similarity of normalized \LaTeX{} token sequences and use F1 for character-level
text styles and paragraph starts.

Applicable categories can vary by parser. A missing or extra table earns zero credit. We omit
the table category if neither transcription contains a table.
For parser $p$ and document $d$, let $A(p,d)$ denote the applicable categories and
$s(p,d,k)\in[0,1]$ the score for category $k$. The document grade is
\[
 S_{\mathrm{doc}}(p,d)=\frac{\sum_{k\in A(p,d)}w_k\,s(p,d,k)}{\sum_{k\in A(p,d)}w_k}.
\]
We weight words by 12 and other categories by 11, then report 100 times the mean grade.

\textbf{Adapted ParseBench-2 score.} We average each ParseBench-2 component~\citep{r14,r22}
over applicable pages within a document, then average the available components equally.
For each of these three systems, text contributes on 618 pages, tables on 259 and layout on 108.

\textbf{Cost per page.} We divide each run's charges by the 644 pages attempted, including
pages outside the paired comparison. For GPT and Claude, we estimate charges from recorded
usage at the same rates for new and reused responses, excluding discounts and taxes.

\begin{itemize}[leftmargin=1.3em,itemsep=3pt,topsep=3pt]
\item \textbf{Pulse Ultra 3 / Ultra OCR.} No per-page price was available for this run.
\item \textbf{GPT and Claude.} Per million tokens, GPT cost \$2 for uncached input, \$10 for
output, \$0.10 for cache reads and \$2.50 for cache writes~\citep{r20}. Claude cost \$4 for input
and \$20 for output~\citep{r21}. Totals were \$71.4295 for GPT and \$204.1309 for Claude.
\item \textbf{DeepSeek, Kimi and Nemotron.} We use the OpenRouter charges including retries
(Appendix~\ref{app:E.4}).
\end{itemize}

\clearpage
\subsection{Provider setup and parameters}\label{app:E.2}

Tables~\ref{tab:E2} and~\ref{tab:E3} summarize the parser settings and model requests.

\CarpTableETwo
\FloatBarrier

Each model received one PNG per page and its dimensions. We rendered at 150 DPI and
limited the longer edge to 1,600 pixels, preserving the aspect ratio.

\CarpTableEThree
\FloatBarrier

\textbf{Prompt and output format.} All five models received the same
\href{https://github.com/Pulse-Software-Corp/CaRP/blob/546d1f5379f6e3d5a70864d58b239900e9183b2a/src/carp/providers/llm_contract.py}{\texttt{llm-self-report} prompt and response schema}~\citep{r13}.
We asked for the probability of exact word transcription, including case and punctuation, and
the expected normalized character similarity of each block, ignoring markup. The schema
allowed a score in $[0,1]$ or \texttt{null} and specified boxes in pixels from the top left of the
image. No model saw the ground truth.

\textbf{Saved responses.} We reran Pulse Ultra OCR on all 300 PDFs. GPT and Claude each
reused responses for 26 PDFs (55 pages) under identical conditions. Ultra 3 did not record reuse.
Costs include successful retries. Four failed GPT requests and one Claude timeout lacked usage data.

\subsection{Confidence fields, coordinate checks and reproducibility}\label{app:E.3}

\textbf{Confidence fields.} All returned words had numeric confidence (Table~\ref{tab:E4}).
For Pulse Ultra 3, we used the provider's calibrated block similarity score as supplied and
kept the content of one page reported as truncated.

\textbf{Coordinate checks.} We used the same 108 pages from 58 PDFs for layout scoring across systems.
Checking page dimensions cannot establish that a box encloses the intended text. For block
confidence, we used each system's own matches (Appendix~\ref{app:B.2}).

\textbf{Reproduction.} Use the cited code, input and prediction revisions~\citep{r13,r15,results}. From the repository
root, run \verb|uv sync --locked| with Python 3.12. Keep both dataset directory trees intact.
Run the offline benchmark with a new output directory.

\begin{small}
\begin{verbatim}
uv run --offline carp benchmark --study paired --metrics both \
  --benchmark data/CaRP-300 --results data/CaRP-300-Results \
  --output scores
\end{verbatim}
\end{small}
In \verb|scores/|, see \verb|scores.csv| for 1,798 document grades, \verb|intervals.csv| for the 298-PDF
summaries and \verb|confidence.csv| for confidence metrics. Compute Table~\ref{tab:6} separately
using Appendix~\ref{app:B.3}. Appendix~\ref{app:F} also requires separate scoring under each rule.

\clearpage

\subsection{Run completion and scored coverage}\label{app:E.4}

We ran DeepSeek, Kimi and Nemotron through OpenRouter using the same prompt, schema,
image settings and 128,000-token limit per page as GPT and Claude. We fixed the serving
provider for each model and disabled fallback. DeepInfra served DeepSeek V4.1 Flash
(FP8) and Kimi K3.1 Pro (BF16), both with high reasoning effort. Crusoe served Nemotron
3.5 Super VL (BF16) with reasoning enabled.

\textbf{Completion.} DeepSeek completed all 644 pages. We retried four truncated Nemotron
pages once under the same settings and recovered three. Kimi and Nemotron each completed
643 pages. They reached the token limit on different challenge PDFs, so we excluded both
PDFs for all seven systems. This left 248 challenge PDFs and 50 controls (638 pages).
After the filter in Section~\ref{sec:4.1}, Kimi returned no words on ten pages and DeepSeek on one.
DeepSeek returned 17 words across five additional pages, all with unknown outcomes. In total,
six pages had no scorable DeepSeek words. Words with unknown outcomes count toward the
review budget. Omitted words do not. Neither contributes to the observed error count.

\textbf{Cost.} Including retries, DeepSeek cost \$7.87, Kimi \$119.50 and Nemotron \$8.74.

\begin{table}[!htbp]
  \CarpTableStyle\CarpDataRows
  \caption{Confidence and outcome availability on 298 shared PDFs}\label{tab:E4}
  \begin{tabular}{Q{.23}U{.135}U{.16}U{.16}U{.16}U{.155}}
    \CarpTop
    \CarpHead{System} & \CarpHead{Unit} & \CarpHead{Returned} & \CarpHead{Numeric\newline confidence} & \CarpHead{Known\newline outcome} & \CarpHead{Scored} \\
    \CarpMid
    Pulse Ultra OCR & Word & 243,717 & 243,717 & 234,350 & 234,350 \\
    GPT-6.2 Sol & Word & 246,400 & 246,400 & 236,293 & 236,293 \\
    Claude Opus 5.5 & Word & 238,256 & 238,256 & 231,640 & 231,640 \\
    Kimi K3.1 Pro & Word & 233,950 & 233,950 & 225,982 & 225,982 \\
    DeepSeek V4.1 & Word & 236,825 & 236,825 & 229,642 & 229,642 \\
    Nemotron 3.5 & Word & 238,279 & 238,279 & 235,130 & 235,130 \\
    \CarpMid
    Pulse Ultra 3 & Block & 11,990 & 11,643 & 10,569 & 10,566 \\
    GPT-6.2 Sol & Block & 10,185 & 10,181 & 8,865 & 8,865 \\
    Claude Opus 5.5 & Block & 11,796 & 11,782 & 10,438 & 10,438 \\
    Kimi K3.1 Pro & Block & 10,344 & 10,332 & 8,630 & 8,630 \\
    DeepSeek V4.1 & Block & 9,906 & 9,906 & 3,273 & 3,273 \\
    Nemotron 3.5 & Block & 8,898 & 8,898 & 781 & 781 \\
    \CarpBottom
  \end{tabular}
  \CarpNote{A scored output has both a numeric confidence and a known outcome. An output
  can meet one condition without meeting the other.}
\end{table}
\FloatBarrier

\FloatBarrier

\clearpage
\CarpAppendix{Sensitivity to the choice of correctness rule}
\subsection{Alternative correctness rules for words}\label{app:F.1}
We fixed the predictions and confidence scores on the same 298 PDFs and varied the correctness
rule for Pulse Ultra OCR (words), Pulse Ultra 3 (blocks), GPT and Claude. We recomputed all three
word comparisons with a common mapping from tokens to words. The resulting subsets differ
from those in the previous analysis. Table~\ref{tab:E1} reports document scores separately.

We measured coverage over all outputs returned by each parser. To compare confidence
metrics, we used only the outputs that all four rules could score. Across parsers, this left
683,915 words and 29,864 blocks. For retained error, we further restricted this set to
outputs with $C\ge0.95$.

\textbf{Pulse.} We apply the word agreement rule from Appendix~\ref{app:D} to the shared words.
Pulse Ultra OCR's AUROC was 0.909 on all 234,350 scored words (Table~\ref{tab:3}) and
0.912 on the 228,792 shared words (Table~\ref{tab:F1}).

\textbf{OmniDocBench~\citep{r9}.} For each word with a Pulse label, we joined its aligned reference
tokens in order. We compared the two strings after \href{https://github.com/opendatalab/OmniDocBench/tree/ae0617a6d15daadc7f80ccb26dfee7f25503bca3}{normalization}, which preserves case and
removes whitespace and most punctuation. Pure insertions count as errors. Unresolved words
and empty normalized strings remain unknown.

\textbf{ParseBench-2~\citep{r14,r22}.} We tokenized each word separately, then scored the concatenated
tokens against the page reference. All tokens must earn \href{https://github.com/run-llama/ParseBench/blob/c61ff10646107900fdd400c6b3048e5f15f88cc2/src/parse_bench/evaluation/metrics/parse/text_next.py}{content credit}, including credit for moves
or formatting. Words without tokens or a Pulse label remain unknown.

\textbf{Omni Parse Bench~\citep{r24}.} We used version 1.12.1 and set
\texttt{OPB\_RAISE\_SCORER\_ERRORS=1} before importing the scorer. We ran \texttt{verbatim} tests
with zero allowed edits on normalized visible text, using the OmniDocBench alignment
and insertion rules. Invalid test spans remain unknown.

\CarpTableFOne
\FloatBarrier
GPT had the lowest observed ECE under three rules. Under Omni Parse Bench, Claude had
the lowest ECE. Pulse Ultra OCR and Claude both had an AUROC of 0.912 under the Pulse rule.

\clearpage
\subsection{Block similarity and full-credit comparisons}\label{app:F.2}

\textbf{Partial credit.} We hold the block matches fixed. Table~\ref{tab:F2} compares the
three continuous rules on blocks that all four rules can evaluate.
Our default rule uses normalized character similarity. OmniDocBench applies the same form of similarity
to normalized visible text, including table cells, falling back to the original string when
normalization empties it. ParseBench-2 uses its
\href{https://github.com/run-llama/ParseBench/blob/c61ff10646107900fdd400c6b3048e5f15f88cc2/src/parse_bench/evaluation/metrics/parse/text_next.py}{severity-aware text-fidelity score}.
This changes the calibration target even for models prompted to predict character similarity.

\CarpTableFTwo
\FloatBarrier

ECE and MSE use continuous correctness $Y_u^{\mathrm b}$. For AUROC, error AP and retained
error, a block fails if its correctness falls below $\tau=0.95$. We retain blocks with reported
confidence $C_u\ge0.95$. Among Claude's 8,257 retained shared blocks, the error rate rose
by 1.88 percentage points under OmniDocBench (95\% interval $[1.30,2.48]$) and by 0.11 points
under ParseBench-2 (interval $[-0.25,0.45]$) relative to the default rule.

\textbf{Full credit.} Omni Parse Bench returns a binary verdict. We applied its
\texttt{verbatim} test to each block's visible text and required full credit under each
continuous rule. Across systems, 8.97--12.22\% of retained blocks failed the \texttt{verbatim}
test, compared with 4.82--10.04\% under the default normalized exact match (Table~\ref{tab:F3}).

\CarpTableFThree
\FloatBarrier

\clearpage
\subsection{Paired changes and reliability diagrams}\label{app:F.3}
We sorted the 298 documents by identifier. With NumPy's \texttt{default\_rng(20261210)}, we drew
1,000 multinomial count vectors, each with 298 trials and probability $1/298$ per document.
We used the same counts for every rule.
Figures~\ref{fig:F1} and~\ref{fig:F2} show only partial-credit rules for blocks.

\CarpFigureFOne
\FloatBarrier
For Pulse Ultra OCR, the estimated change in ECE on shared words relative to the Pulse rule
was $0.78$ percentage points (95\% interval $[0.50,1.04]$) under ParseBench-2
and $-0.34$ percentage points (95\% interval $[-0.90,0.20]$) under Omni Parse Bench.

\clearpage
\CarpFigureFTwo
\FloatBarrier

\end{document}